\documentclass{article} 
\usepackage{iclr2027_conference,times}

\usepackage{amsmath,amsfonts,bm}

\def\eqref#1{equation~\ref{#1}}

\def\1{\bm{1}}

\DeclareMathAlphabet{\mathsfit}{\encodingdefault}{\sfdefault}{m}{sl}
\SetMathAlphabet{\mathsfit}{bold}{\encodingdefault}{\sfdefault}{bx}{n}

\usepackage{hyperref}
\usepackage{url}

\title{Beyond Global Thresholds: Token-Level Calibrated Adaptive Parallel Decoding for Diffusion Language Models}

\author{%
\begin{minipage}[t]{\dimexpr\linewidth-2\tabcolsep\relax}
\centering
\textbf{Mingyu Cao$^{1,\dagger}$, Liang He$^{2,\dagger}$, Lingfei Qian$^{3}$, Yan Wang$^{3}$, Da Li$^{4}$, Xilu Wang$^{1}$, Lu Yin$^{5,\ddagger}$} \\
\normalfont
$^{1}$University of Surrey \quad
$^{2}$Tongji University \quad
$^{3}$Yale University \\
$^{4}$University of York \quad
$^{5}$Shenzhen University of Advanced Technology
\end{minipage}
}

\newcommand{\method}{TELL}
\usepackage{graphicx}
\usepackage{algorithm}
\usepackage{algorithmic}
\usepackage[table]{xcolor}
\usepackage{booktabs}
\usepackage{multirow}
\usepackage{amsmath}
\usepackage{amssymb}
\usepackage{hyperref}
\usepackage{url}

\newif\iftablecolor
\tablecolortrue  

\newcommand{\myrowcolor}[1]{%
\iftablecolor
\rowcolor{#1}
\fi
}

\definecolor{PurpleGroup}{RGB}{165,140,200}
\definecolor{PurpleLight}{RGB}{235,230,245}
\definecolor{OrangeGroup}{RGB}{231,111,81}
\definecolor{OrangeLight}{RGB}{250,220,210}

\usepackage{xcolor}
\definecolor{rebuttalblue}{RGB}{0, 0, 0}
\newcommand{\rebuttaltext}[1]{\textcolor{rebuttalblue}{#1}}

\iclrfinalcopy 
\begin{document}

\maketitle
\begingroup
\renewcommand{\thefootnote}{}%
\footnotetext{$^\dagger$ Equal contribution. $^\ddagger$ Corresponding author. Email: \texttt{yinlu@suat-sz.edu.cn}.}
\endgroup

\begin{abstract}
Diffusion language models (DLMs) are a promising alternative to
autoregressive models because they can generate multiple tokens in parallel.
However, they remain slow in practice because inference requires many
denoising steps. Recent methods accelerate inference by using a fixed
confidence threshold to decide which tokens can be decoded in parallel.
Such methods implicitly treat confidence as having the same meaning across
different predicted tokens. In this work, we show that different tokens
exhibit substantially different final-consistency rates even at similar
confidence levels, revealing systematic token-dependent variation in the
confidence--stability relationship. Based on this observation, we propose \textbf{T}ok\textbf{E}n-\textbf{L}evel ca\textbf{L}ibrated Adaptive Parallel Decoding (\textbf{TELL}), which estimates
a separate confidence threshold for each token from offline denoising traces.
During inference, these thresholds are used through a simple token-level lookup
to guide adaptive parallel decoding without additional training, neural
components, or model forward passes. Experiments on mathematical reasoning
and code-generation tasks show that TELL improves the speed--quality
trade-off over fixed-threshold baselines while maintaining comparable task
performance. Overall, our results demonstrate the effectiveness of calibrating
confidence thresholds at the token level for efficient diffusion language
model inference. Code is available at
\url{https://github.com/duterscmy/TELL}.
\end{abstract}

\section{Introduction}

Diffusion language models (DLMs)~\citep{song2025seed,li2025survey} promise a fundamental departure from the rigid left-to-right constraints of autoregressive generation, offering flexible token orderings and the tantalizing possibility of decoding multiple tokens in parallel. In practice, however, this theoretical parallelism is notoriously brittle. State-of-the-art DLMs, such as LLaDA~\citep{nie2026large,zhu2026llada,bie2025llada2}, Dream~\citep{ye2025dream}, and SDAR~\citep{cheng2026sdar}, still rely on hundreds of sequential denoising steps, as aggressive parallel decoding often severely degrades generation quality. This creates a critical bottleneck: how can we accelerate DLM inference without sacrificing performance?

A widely used solution to reduce the number of denoising steps is confidence-aware adaptive parallel decoding (APD)~\citep{wu2025fast,israel2026accelerating,cao2026search}. At each denoising step, the model predicts a token and an associated confidence score for every masked position. Tokens whose confidence exceeds a fixed global threshold (e.g., 0.9) are committed in parallel, while the remaining tokens stay masked for future refinement. This simple strategy has been widely adopted in recent acceleration methods because it avoids prematurely committing low-confidence tokens. However, fixed-threshold decoding relies on a strong implicit assumption: confidence scores are comparable and equally calibrated across different tokens. 
This assumption raises a fundamental question: do different tokens exhibit distinct confidence dynamics and final-consistency criterion during decoding? 
If so, \textbf{should different tokens be assigned different thresholds for adaptive parallel decoding?}

\begin{figure}[th]
    \centering
    \includegraphics[width=0.70\linewidth]{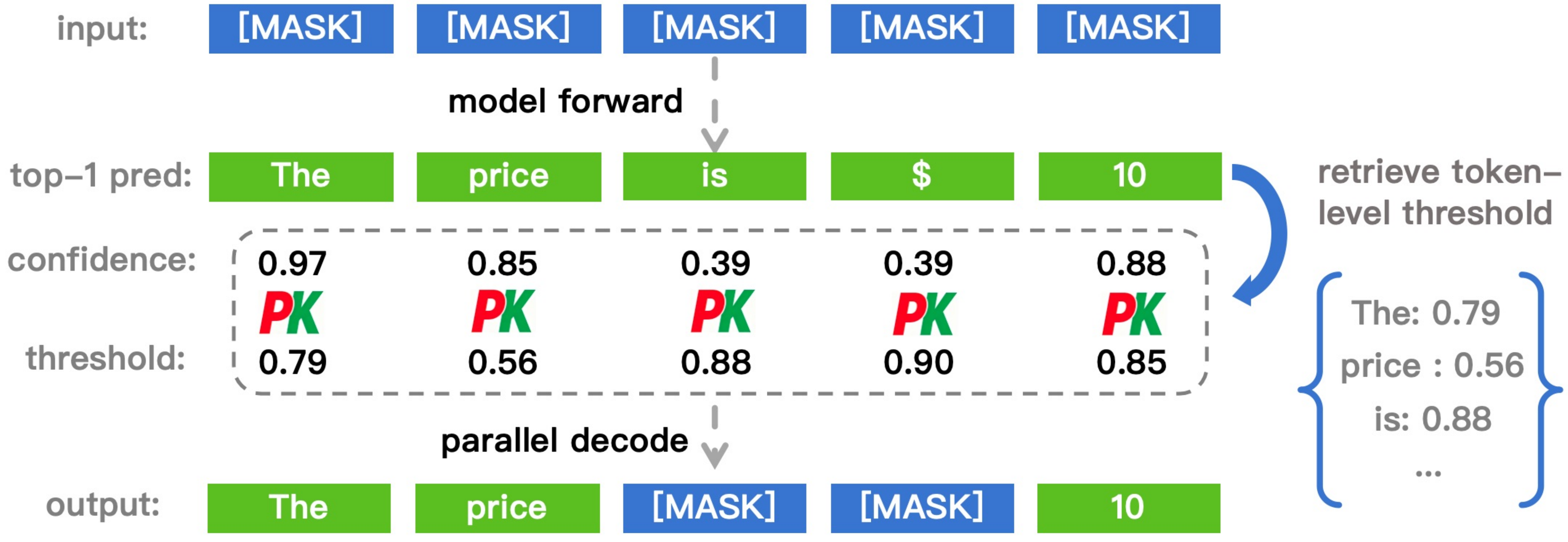}
    \caption{
    Illustration of a single decoding step in Token-Level Calibrated Adaptive Parallel Decoding (\method{}).
    \textit{PK} represents the token-wise comparison between decoding confidence and the corresponding token-specific threshold.
    }
    \label{fig:decode_process}
\end{figure}

We analyze the confidence dynamics during the decoding process of DLMs. First, we observe that tokens differ substantially in their average decoding confidence. Under a single fixed threshold, frequent but relatively low-confidence tokens are often not selected for parallel decoding, thereby reducing overall decoding efficiency. Second, we find that even at early decoding steps, some low-confidence tokens already match the final decoded result. Moreover, higher confidence generally correlates with a higher probability of being consistent with the final output.

These findings motivate us to calibrate token-specific thresholds based on
the observed relationship between decoding confidence and final consistency.
We propose \textbf{T}ok\textbf{E}n-\textbf{L}evel ca\textbf{L}ibrated Adaptive Parallel Decoding (\textbf{TELL}), an
interpretable and plug-and-play method that estimates token-specific thresholds
from offline denoising traces. At inference time, TELL simply replaces the
shared global threshold with a token-specific lookup, requiring no additional
training, neural modules, or model forward passes. This allows the decoding
policy to commit different predicted tokens at different confidence levels and
improves the speed--quality trade-off of confidence-aware adaptive parallel
decoding.

Our contributions are as follows:
\begin{itemize}
    \renewcommand\labelitemi{$\blacktriangleright$}
    \item We show that confidence--stability relationships vary across tokens,
    making a shared global threshold suboptimal.
    \item We propose \method{}, a simple plug-and-play token-level calibration
    method requiring no additional training or forward passes.
    \item We demonstrate improved speed--quality trade-offs across models and
    benchmarks.
\end{itemize}

\section{Related Work}

\paragraph{Diffusion language models}
Diffusion language models generate text through iterative denoising rather than strict left-to-right factorization. Early work~\citep{gong2022diffuseq,han2023ssd,gong2023diffuseq} explored discrete or continuous diffusion formulations for text generation, while recent large-scale DLMs have substantially narrowed the gap with autoregressive LLMs~\citep{touvron2023llama,qwen2025qwen25technicalreport}. LLaDA~\citep{nie2026large} scales masked diffusion language modeling to the 8B-parameter regime and demonstrates competitive instruction-following and reasoning ability. Dream~\citep{ye2025dream} further improves large-scale diffusion language modeling through AR-based initialization and token-level noise rescheduling, showing strong planning and flexible inference capabilities. Other recent models, such as SDAR~\citep{cheng2026sdar}, explore hybrid diffusion-autoregressive paradigms that combine the training efficiency of autoregressive models with the parallel inference potential of diffusion models. These models establish DLMs as a viable generation paradigm, but their practical inference efficiency still depends heavily on the decoding algorithm.

\paragraph{Inference acceleration for DLMs}
Recent work improves diffusion language model efficiency from different perspectives. Fast-dLLM~\citep{wu2025fast} uses block-wise KV caching and confidence-based parallel decoding to improve throughput. WINO~\citep{hong2025wide} introduces a draft-and-verify mechanism with token re-masking for unreliable predictions. SlowFast Sampling~\citep{wei2025accelerating} alternates between fast and slow decoding stages based on confidence and convergence signals. Prophet~\citep{li2025diffusion} performs sequence-level early stopping by exploiting the observation that DLMs often stabilize before the final denoising step. Our method follows widely used confidence-aware adaptive parallel decoding~\citep{wu2025fast,israel2026accelerating}, but shows that a single fixed threshold is suboptimal due to strong token-level final-consistency differences. We propose calibrated token-level thresholds to enable more fine-grained commitment decisions. \method{} can also be viewed as a form of token-level early stopping. Unlike Prophet's sequence-level criterion, our method allows different tokens to be committed at different confidence levels.

\paragraph{Dynamic thresholding for DLMs}
Recent work replaces fixed confidence thresholds with adaptive token-selection signals. Dynamic-dLLM~\citep{wu2026dynamic} uses the second-highest probability as a model-concentration signal to update token-level thresholds. Jot~\citep{kohut2026just} performs token-level early stopping using local confidence, while STaRR~\citep{sun2026starrspatialtemporaltokendynamicsawareresponsive} exploits temporal variance and spatial deviance to control token refinement. OSDT~\citep{shen2025beyond} calibrates a threshold schedule from a single sample, and Learn2PD~\citep{bao2025learning} trains a lightweight filter for token-commitment decisions. Other training-free approaches leverage prediction history: CreditDecoding~\citep{wang-etal-2026-creditdecoding} accumulates historical logits, DecoCal~\citep{xu-etal-2026-decocal} calibrates confidence across denoising steps and allows premature commitments to be revised, and KLASS~\citep{kim2026klassklguidedfastinference} uses inter-step KL divergence to identify stable predictions.

These methods primarily adapt token-commitment decisions online using
current or history-dependent decoding signals. In contrast, \method{}
performs \textbf{offline token-level calibration} and offers a
\textbf{plug-and-play} alternative: it requires no additional neural module
or model forward pass, and can be integrated into existing confidence-based
APD methods by simply replacing the global threshold with a token-specific
lookup. This provides an interpretable token-level calibration criterion
based on empirical final consistency.

\section{Findings}
\label{sec:finding}
We analyze all-step denoising traces to study differences in token-level confidence during decoding and their impact on generation. At each denoising step, for all masked positions, we record the top-1 prediction of the model and its confidence, and compare them with the final output of the model. We adopt block-wise diffusion decoding for inference, which enables further acceleration via KV-cache reuse and offers better practical efficiency than standard pure diffusion decoding.

\begin{figure*}[tp]
    \centering
    \includegraphics[width=0.70\textwidth]{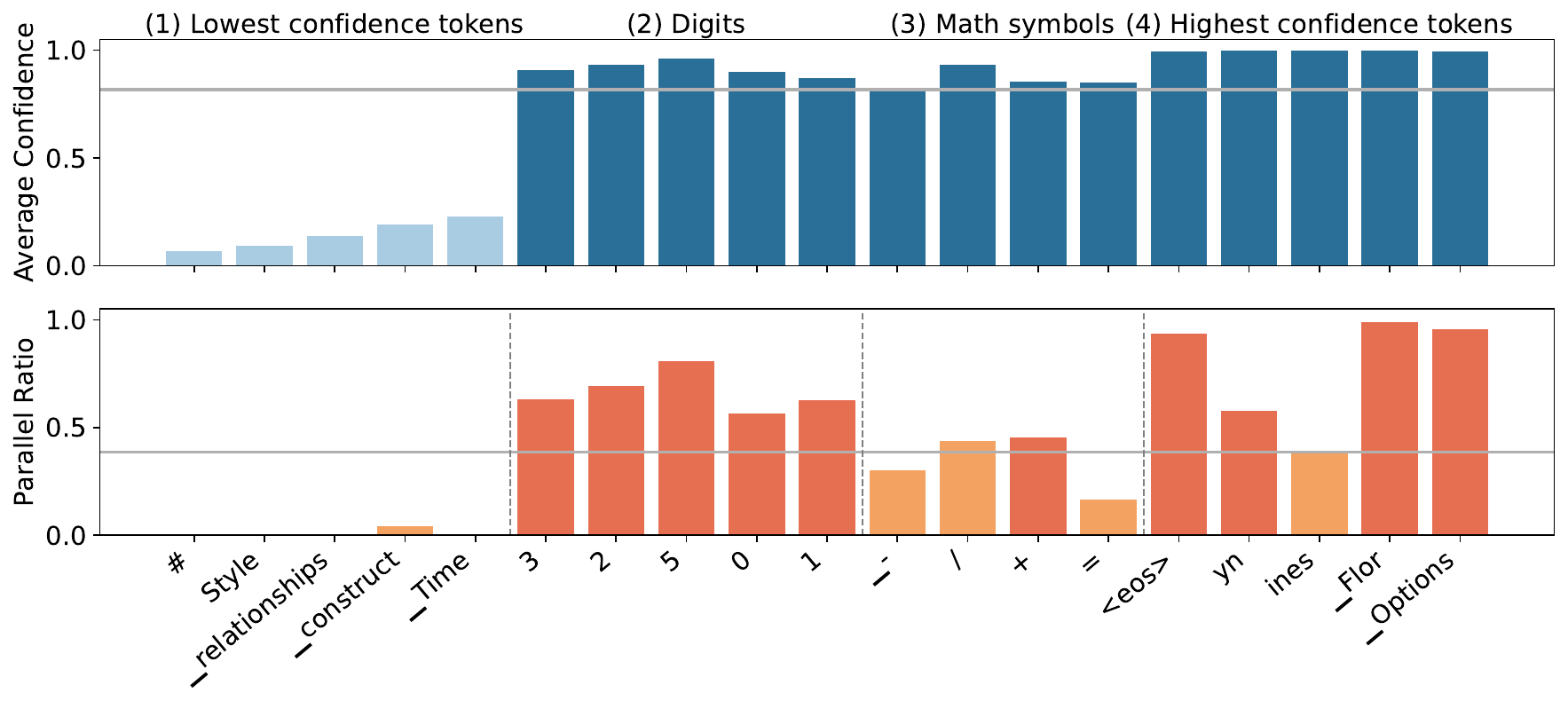}
    \caption{
    Token-level confidence and parallel decoding ratio across 4 groups of tokens. Top: average decoding confidence. Bottom: parallel decoding ratio. Results show that decoding confidence varies across tokens, indicating that \textbf{a fixed global threshold has limitations}. The gray dashed line indicates the mean confidence over the top-500 most frequent tokens, while lighter bars denote values below the mean.
    }
    \label{fig:token_confidence}
\end{figure*}

\paragraph{Finding 1: Token-level confidence varies significantly across tokens.}
We first investigate whether different tokens exhibit variation in decoding confidence. We select the top-500 most frequent tokens, as these tokens appear more frequently during generation and therefore have a larger impact on the overall decoding process. We then select four representative token groups from these frequent tokens: (a) lowest-confidence tokens, (b) digits, (c) math symbols, and (d) highest-confidence tokens. We compute the average decoding confidence of each token across all samples, as shown in Figure~\ref{fig:token_confidence} (top).

We observe that certain tokens, such as ``relationships'' and ``construct'', consistently exhibit very low average confidence. In contrast, tokens that are typically considered difficult, such as digits and math symbols, surprisingly show higher confidence values. Therefore, a global fixed threshold $\tau$ cannot be well calibrated across all tokens simultaneously. For tokens that are consistently decoded with low confidence, even when the model repeatedly predicts them as top-1, their confidence often remains below the global threshold. We further apply adaptive parallel decoding~\citep{wu2025fast} and measure the proportion of each token committed through the parallel decoding mode, as shown in Figure~\ref{fig:token_confidence} (bottom). These tokens are rarely committed early, leading to reduced throughput and weakening the practical efficiency gains of parallel decoding.

\begin{figure}[ht]
    \centering
    \includegraphics[width=0.60\columnwidth]{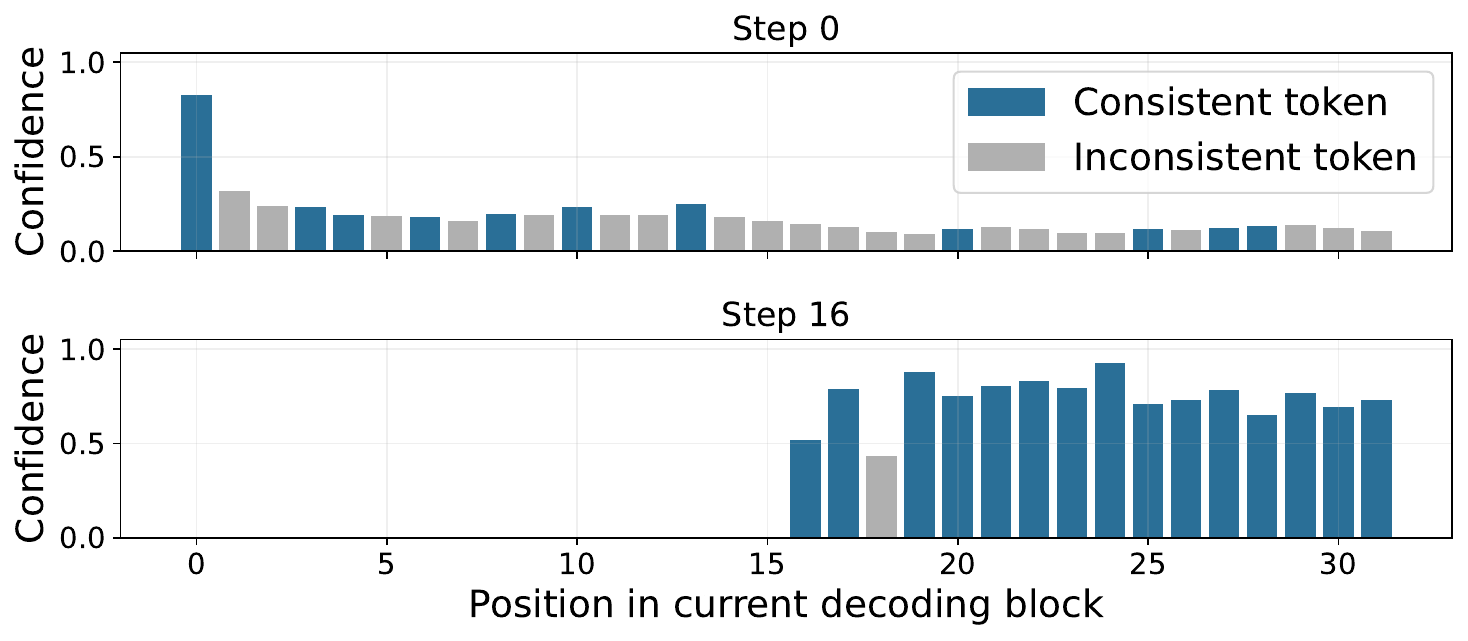}
    \caption{
    Token-level decoding consistency within a block. The top and bottom figures correspond to the first and halfway decoding steps. Blue indicates tokens whose predictions are already \textbf{consistent} with the final decoded output.
    }
    \label{fig:block_decoding}
\end{figure}

\paragraph{Finding 2: Low-confidence tokens show early-stopping behavior.}
We find that in many cases, the current top-1 prediction has moderate confidence but already matches the final-step decoding result. As shown in Figure~\ref{fig:block_decoding}, we show a block at the first step (top) and at the middle step (bottom), and report token-level confidence. We mark in blue the positions where the prediction already matches the final output. At step 0, although confidences are relatively low, 11/32 tokens are already consistent with the final-step result. This effect becomes stronger at step 16, where almost all tokens match the final-step output, even though confidence still varies. In other words, some tokens meet an early-stopping condition before they become highly confident. This suggests that setting a fixed threshold is too conservative.

\begin{figure}[th]
    \centering
    \includegraphics[width=0.80\columnwidth]{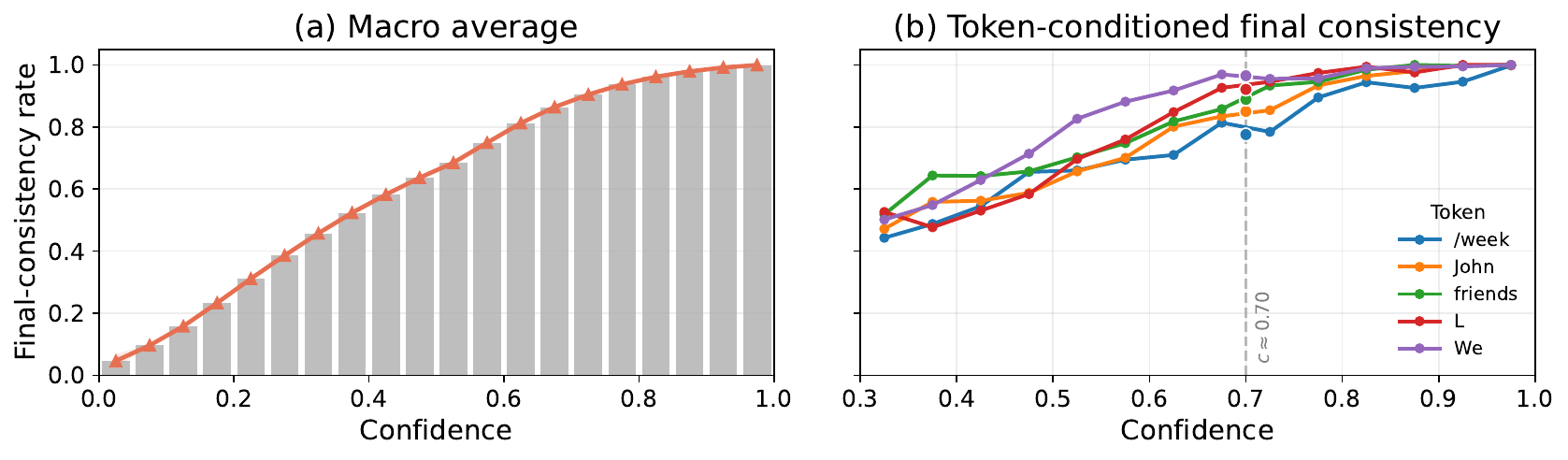}
    \caption{
    Confidence--final-consistency relationship.
    (a) Final consistency increases with confidence across tokens.
    (b) Different tokens exhibit different final-consistency rates at the same confidence level, motivating token-specific calibration.
    }
    \label{fig:final_consist}
\end{figure}

\paragraph{Finding 3: Confidence is positively associated with final consistency, but the relationship is token-dependent.}
Our goal is to determine when an intermediate token prediction can be
committed early based on its confidence and empirical final consistency.
At each denoising step, \textbf{confidence} is the model probability assigned to the current top-1 prediction.
We define \textbf{final consistency} as whether this intermediate prediction matches the token produced by the final conservative decoding result.
Thus, final consistency measures whether an intermediate prediction already
agrees with the final decoded token, rather than whether it matches the
ground-truth answer.

As shown in Figure~\ref{fig:final_consist}(a), the final-consistency rate increases steadily with confidence, indicating that confidence provides a useful signal of prediction stability.
However, this relationship is not identical across tokens.
Figure~\ref{fig:final_consist}(b) shows token-conditioned final-consistency curves for representative tokens.
Even at the same confidence level, such as $c\approx0.70$, different tokens exhibit noticeably different final-consistency rates.
Therefore, a single global confidence threshold does not correspond to the same final-consistency level for every token. This observation motivates token-specific calibration: instead of using one shared threshold for all tokens, we estimate a separate confidence threshold for each token according to its own confidence--final-consistency relationship.

\section{Method}

Based on these findings, we propose a lightweight and interpretable token-level thresholding framework, Token-Level Calibrated Adaptive Parallel Decoding (\textbf{\method{}}). 
In the offline stage, \method{} estimates token-specific confidence thresholds from denoising traces by calibrating the relationship between confidence and final consistency, and stores them as a lookup table aligned with the model vocabulary. 
During inference, the calibrated thresholds are directly applied to confidence-aware adaptive parallel decoding, enabling token-wise commitment decisions without additional model computation. Figure~\ref{fig:decode_process} illustrates the inference process of \method{}. 

\subsection{Self-Final Consistency for Token-Level Calibration}

\paragraph{Denoising traces.}
Given a prompt $x_{1:m}$, a DLM generates a continuation of length $n$ by iteratively filling masked positions. At each denoising step $t$, for each still-masked position $i$, the model outputs a distribution over the vocabulary. We denote the top-1 predicted token by
\[
\hat{v}_{i,t} = \arg\max_v p_\theta(v \mid x_t, i),
\]
and its confidence by
\[
c_{i,t} = p_\theta(\hat{v}_{i,t} \mid x_t, i).
\]
In practice, $c_{i,t}$ is the top-1 probability after softmax. Other confidence definitions, such as confidence margin or negative entropy, can also be used, but we use top-1 probability as the default.

\paragraph{Self-final consistency.}
In many reasoning and coding tasks, supervision is only available at the
sequence level, such as whether the final answer is correct or whether generated
code passes the tests. Such feedback does not directly provide token-level
signals for calibrating when an intermediate prediction can be committed.

We therefore construct a token-level calibration signal from the model's own
denoising trajectory. We obtain a reference sequence using standard block-wise
decoding with 256 denoising steps and a block size of 32, without adaptive early
commitment. Let $y_i^*$ denote the final token at generation position $i$ in
this reference sequence. For each intermediate prediction at position $i$ and
denoising step $t$, we define the binary final-consistency label:
\[
z_{i,t} = \mathbb{I}[\hat{v}_{i,t}=y_i^\star].
\]
This label measures whether the current top-1 prediction agrees with the final
token produced by standard decoding. It requires no ground-truth annotation and
can be computed directly from offline denoising traces. We use this empirical
final-consistency signal to calibrate token-specific confidence thresholds.

\paragraph{Empirical consistency target.}
For each token $v$, we collect all trace records where the current top-1
prediction equals $v$:
\[
D_v = \{(c_{i,t}, z_{i,t}) : \hat{v}_{i,t} = v\}.
\]
Given a candidate threshold $\tau$, we estimate the empirical
final-consistency rate of token $v$ above $\tau$:
\[
R_v(\tau)
=
\frac{
\sum_{(c,z)\in D_v} \mathbb{I}[c \geq \tau] z
}{
\sum_{(c,z)\in D_v} \mathbb{I}[c \geq \tau]
}.
\]
We choose the lowest threshold that satisfies a target empirical
final-consistency level $\rho$:
\[
\tau_v =
\min
\left\{
\tau :
R_v(\tau) \geq \rho,\;
N_v \geq N_{\min},\;
A_v(\tau) \geq A_{\min}
\right\},
\]
where $N_v$ denotes the total number of calibration observations for token
$v$, and $A_v(\tau)$ denotes the number of observations whose confidence
exceeds $\tau$. $N_{\min}$ and $A_{\min}$ are support constraints used to
avoid unstable estimates for rare tokens or thresholds with insufficient
calibration samples. Importantly, $\rho$ is an empirical calibration criterion
defined on offline denoising traces rather than a guarantee on the subsequent
accelerated decoding trajectory.

\paragraph{Fallback and threshold capping.}
Not all tokens have enough calibration records. If a token does not satisfy the support constraints, we assign it a default threshold $\tau_{\mathrm{default}}$. 
To avoid overly conservative token-specific thresholds, we cap all thresholds by a maximum value:
\[
\tau_v \leftarrow \min(\tau_v,\tau_{\max}).
\]
In our implementation, $\tau_{\max}$ is set to the default threshold, so calibrated thresholds can relax token-specific acceptance but cannot become more conservative than the chosen global maximum.

\subsection{Calibrated Confidence-Aware Adaptive Decoding}

After calibration, we obtain a token-threshold table
$\{\tau_v\}_{v\in\mathcal{V}}$.
At inference time, we use this table to replace the fixed global threshold
in confidence-based adaptive parallel decoding.
The detailed inference procedure is provided in Appendix~\ref{app:inference_algorithm}.

\paragraph{Token-wise threshold lookup.}
At each decoding step, the model predicts a top-1 token $\hat{v}_i$
and its confidence $c_i$ for each masked position $i$.
We retrieve the corresponding token-specific threshold:
\[
\tau_i = \tau_{\hat{v}_i}.
\]
If $\hat{v}_i$ does not have a calibrated threshold, we use
$\tau_{\mathrm{default}}$.
A position is eligible for parallel commitment if
\[
c_i \ge \tau_i.
\]

\paragraph{Parallel commitment.}
Let $\mathcal{S}$ denote the set of masked positions whose confidence exceeds
their token-specific thresholds:
\[
\mathcal{S}
=
\{i : c_i \geq \tau_{\hat{v}_i}\}.
\]
All positions in $\mathcal{S}$ are committed in parallel using their top-1
predictions:
\[
\hat{v}_i,\qquad \forall i \in \mathcal{S}.
\]
In this way, TELL can adaptively commit different numbers of tokens at each
decoding step according to their token-specific calibrated thresholds, without
introducing additional model computation.

\paragraph{Fallback.}
If no masked position satisfies its threshold, we follow standard
adaptive parallel decoding and commit the single highest-confidence
position. Decoding continues until no masked positions remain.

\begin{table}[t]
\caption{Main results on LLaDA-8B-Instruct. We report accuracy, NFE, and speedup.
The values in parentheses denote the maximum and default thresholds
$\tau_{\mathrm{default}}$ used for APD methods.}
\label{tab:main_results}

\begin{center}

\resizebox{\textwidth}{!}{%
\begin{tabular}{l|ccc|ccc|ccc|ccc}
\toprule
Method 
& \multicolumn{3}{c|}{GSM8K}
& \multicolumn{3}{c|}{MATH500}
& \multicolumn{3}{c|}{HumanEval}
& \multicolumn{3}{c}{Average} \\

& Acc & NFE & SpeedUp
& Acc & NFE & SpeedUp
& Acc & NFE & SpeedUp
& Acc & NFE & SpeedUp \\
\midrule

Standard decoding
& 72.9 & 256 & x1.00
& 32.4 & 256 & x1.00
& 38.4 & 256 & x1.00
& 47.9 & 256.0 & x1.00 \\

\midrule
\myrowcolor{gray!10}
\multicolumn{13}{c}{\textbf{Mainstream Acceleration Methods}} \\
\midrule

\myrowcolor{gray!5}
WINO 
& 71.3 & 51.1 & x5.01
& 30.8 & 73.7 & x3.47
& 35.0 & 61.9 & x4.14
& 45.7 & 62.2 & x4.12 \\

\myrowcolor{gray!5}
Prophet 
& 74.2 & 111.1 & x2.30
& 28.6 & 111.8 & x2.29
& 34.1 & 103.2 & x2.48
& 45.6 & 108.7 & x2.36 \\

\midrule
\myrowcolor{blue!10}
\multicolumn{13}{c}{\textbf{Fixed / Dynamic / Learning-based Threshold Methods}} \\
\midrule

\myrowcolor{blue!5}
Fixed APD (0.80) 
& 73.0 & 60.6 & x4.22
& 33.2 & 87.8 & x2.92
& 37.0 & 76.5 & x3.35
& 47.7 & 74.9 & x3.42 \\

\myrowcolor{blue!5}
Fixed APD (0.90) 
& 72.9 & 77.5 & x3.30
& 32.4 & 106.0 & x2.42
& 37.8 & 100.7 & x2.54
& 47.7 & 94.7 & x2.70 \\

\myrowcolor{blue!5}
Dynamic-dLLM 
& 73.0 & 76.8 & x3.33
& 32.0 & 105.0 & x2.43
& 37.2 & 97.5 & x2.62
& 47.4 & 93.1 & x2.75 \\

\myrowcolor{blue!5}
OSDT 
& 68.6 & 40.8 & x6.27
& 30.2 & 61.2 & x4.18
& 27.4 & 61.8 & x4.14
& 42.1 & 54.6 & x4.69 \\

\myrowcolor{blue!5}
Learn2PD 
& 69.9 & 57.8 & x4.43
& 33.4 & 88.4 & x2.90
& 37.8 & 78.8 & x3.25
& 47.0 & 75.0 & x3.41 \\

\midrule
\myrowcolor{orange!15}
\multicolumn{13}{c}{\textbf{Ours: Token-level Calibrated Threshold Method}} \\
\midrule

\myrowcolor{orange!15}
\method{} (0.80) 
& 72.3 & 53.8 & x4.76
& 33.2 & 80.7 & x3.17
& 37.6 & 62.1 & x4.12
& 47.7 & 65.5 & x3.91 \\

\myrowcolor{orange!15}
\method{} (0.90)
& 72.1 & 56.4 & x4.54
& 33.4 & 82.5 & x3.10
& 38.4 & 66.9 & x3.83
& 48.0 & 68.6 & x3.73 \\

\bottomrule
\end{tabular}%
}

\end{center}
\end{table}

\section{Experiments}

\subsection{Setup}

\paragraph{Models and benchmarks.}
We evaluate our method on two diffusion language models: LLaDA-8B-Instruct~\citep{nie2026large} and Dream-7B-Base~\citep{ye2025dream}. Main experiments are conducted on mainstream reasoning and code-generation benchmarks: HumanEval~\citep{chen2021evaluatinglargelanguagemodels}, GSM8K~\citep{cobbe2021training}, and MATH500~\citep{lightman2023lets}. We evaluate LLaDA in the zero-shot setting, while Dream-7B-Base is evaluated in the zero-shot setting on HumanEval and the 3-shot setting on the math reasoning benchmarks. Additional benchmarks for evaluating transferability are described in Section~\ref{sec:analysis}.

\paragraph{Calibration data and implementation.}
We use the Minerva-Math~\citep{lewkowycz2022solvingquantitativereasoningproblems}
training set for calibration. Unless otherwise noted, experiments are conducted on 80GB A100 GPUs; results obtained on 64GB A100 GPUs are listed in Appendix C.1. The maximum generation length is 256 and block size is 32. KV-cache is disabled
for all methods to isolate the effect of the decoding policy. Additional
implementation details and calibration-data analyses are provided in
Appendix~\ref{app:experimental_details}.


\paragraph{Baselines and evaluation.}
We compare against three groups of methods:

\begin{itemize}
    \item \textbf{Fixed-threshold adaptive parallel decoding}, as used in Fast-dLLM~\citep{wu2025fast}, which serves as the main baseline for evaluating token-level calibrated thresholds against a fixed global threshold.

    \item \textbf{Other mainstream acceleration methods}, including Prophet~\citep{li2025diffusion} and WINO~\citep{hong2025wide}, which improve efficiency via sequence-level early-stopping or draft-and-verify strategies for diffusion decoding.

    \item \textbf{Dynamic thresholding and learning-based methods}, including Dynamic-dLLM~\citep{wu2026dynamic} and OSDT~\citep{shen2025beyond}, which dynamically adjust decoding thresholds based on token- or step-level signals, and Learn2PD~\citep{bao2025learning}, which learns a lightweight prediction module for token commitment decisions. 
    Jot~\citep{kohut2026just} is not included in our comparison because its
official implementation was not publicly available during our experimental period.
\end{itemize}

Following prior work~\citep{li2026planverifyfillstructured,wan2026progressiverefinementregulationaccelerating},
we use the number of function evaluations (NFE) as the primary, hardware-agnostic measure of inference cost and report
the corresponding speedup. We additionally report wall-clock throughput and
speedup to confirm that NFE reductions translate into practical gains. All
results are evaluated with \texttt{lm-eval-harness}~\citep{eval-harness} under a
consistent protocol across benchmarks.

\paragraph{Hyperparameters.}
We set $N_{\min}=200$ and $A_{\min}=100$ by default to ensure that each
token has enough calibration samples for stable threshold estimation. The
empirical final consistency target $\rho$ is selected from
$\{1.0, 0.995, 0.990\}$ using a held-out subset of the calibration data,
and we choose $\rho=0.995$ for all final results on both models.


\subsection{Main Results}

Table~\ref{tab:main_results} summarizes the main results on LLaDA-8B-Instruct.
Existing acceleration methods improve efficiency through different mechanisms,
such as heuristic decoding strategies, draft-and-verify, or dynamic thresholding.
However, more aggressive acceleration can come at the cost of generation quality.
For example, OSDT reduces accuracy from 72.9 to 68.6 on GSM8K and from 32.4
to 30.2 on MATH500, while Learn2PD also shows a noticeable drop on GSM8K.

We directly compare TELL with fixed-threshold adaptive parallel decoding
under maximum threshold settings of 0.80 and 0.90. Under both settings,
TELL consistently reduces NFE while maintaining comparable task accuracy.
For example, at a maximum threshold of 0.90, TELL reduces the average NFE
from 94.7 to 68.6 while achieving an average accuracy of 48.0, compared with
47.7 for fixed-threshold APD. These results show that token-level calibration
can improve the speed--quality trade-off beyond a shared global threshold.

\begin{figure}[t]
    \centering

    \begin{minipage}[t]{0.62\textwidth}
        \centering
        \includegraphics[height=3.1cm]{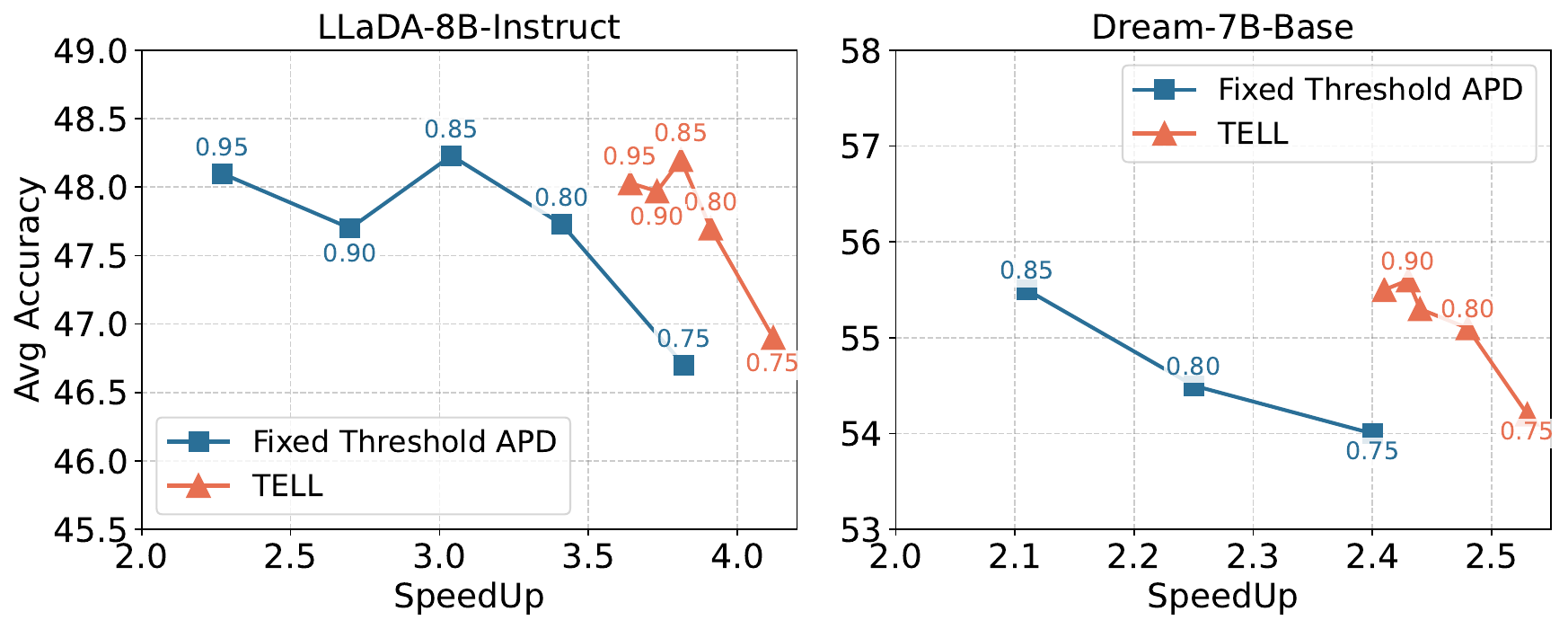}
        \caption{
        Accuracy--speedup trade-off under different threshold settings
(0.75--0.95). Results are shown for LLaDA-8B-Instruct and
Dream-7B-Base.
        }
        \label{fig:pareto_frontier}
    \end{minipage}
    \hfill
    \begin{minipage}[t]{0.35\textwidth}
        \centering
        \includegraphics[height=3.1cm]{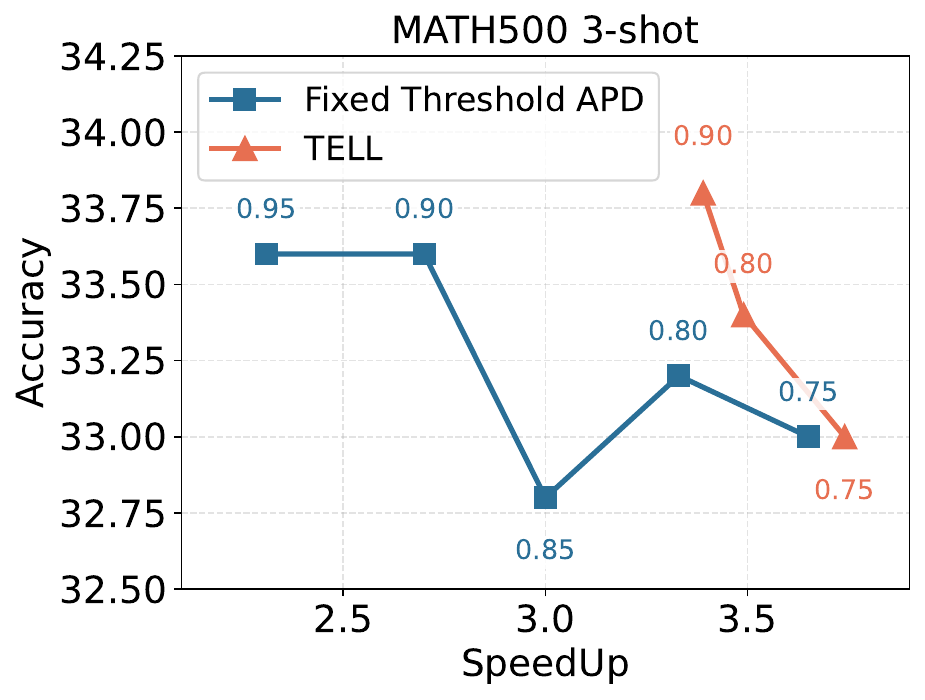}
        \caption{
        Few-shot transfer analysis on MATH500.}
        \label{fig:math500_3shot_pareto}
    \end{minipage}

\end{figure}

For Dream-7B-Base, we provide the full results in
Appendix~\ref{app:dream7b_results} due to space limitations and focus on
LLaDA-8B-Instruct in the main paper.
We further evaluate thresholds from 0.75 to 0.95 and visualize the
speed--accuracy trade-off across different operating points for both models,
as shown in Figure~\ref{fig:pareto_frontier}.
Fixed-threshold APD shows a clear efficiency--accuracy trade-off as the
threshold varies, whereas TELL generally shifts the trade-off toward lower
computational cost at comparable accuracy.
These results show that the benefit of token-level calibration extends across
models and operating points.

\paragraph{Wall-clock efficiency.}
We also evaluate practical inference efficiency under the same hardware and
decoding settings. As shown in Table~\ref{tab:wallclock_results}, the reduction in NFE
translates into higher throughput and real wall-clock acceleration. TELL
achieves higher TPS and wall-clock speedup than fixed-threshold APD across all
three benchmarks.

\begin{table}[t]

\caption{
Wall-clock inference efficiency on LLaDA-8B-Instruct.
TPS denotes generated tokens per second, and speedup is measured relative to standard decoding.
}
\label{tab:wallclock_results}

\begin{center}
\setlength{\tabcolsep}{5pt}

\resizebox{0.70\textwidth}{!}{%
\begin{tabular}{l|cc|cc|cc}
\toprule
\textbf{Method}
& \multicolumn{2}{c|}{\textbf{GSM8K}}
& \multicolumn{2}{c|}{\textbf{MATH500}}
& \multicolumn{2}{c}{\textbf{HumanEval}} \\
& \textbf{TPS}
& \textbf{Speedup $\uparrow$}
& \textbf{TPS}
& \textbf{Speedup $\uparrow$}
& \textbf{TPS}
& \textbf{Speedup $\uparrow$} \\
\midrule

Standard
& 24.8 & 1.00$\times$
& 24.1 & 1.00$\times$
& 21.0 & 1.00$\times$ \\

Fixed APD (0.90)
& 85.6 & 3.45$\times$
& 60.8 & 2.52$\times$
& 56.9 & 2.71$\times$ \\

\myrowcolor{orange!15}
\method{} (0.90)
& 108.5 & 4.37$\times$
& 73.1 & 3.03$\times$
& 82.3 & 3.91$\times$ \\

\bottomrule
\end{tabular}%
}

\end{center}
\end{table}

\subsection{Ablation Studies}

\paragraph{Calibration Data Efficiency.}
We investigate how the number of calibration trajectories affects TELL. Starting from our default setting of 5,000 trajectories, we vary the calibration size from 100 to 5,000. For each size below 5,000, we sample three independent subsets and report the mean and sample standard deviation. As shown in Table~\ref{tab:calibration_size}, even 100 trajectories achieve comparable average accuracy to fixed-threshold APD while substantially reducing NFE. Increasing the calibration size generally further reduces NFE, while accuracy remains broadly stable, suggesting that additional calibration data mainly improves threshold estimation and decoding efficiency.

\begin{table}[t]
\centering
\caption{Effect of calibration data size on LLaDA-8B-Instruct. Results below 5,000 trajectories report mean $\pm$ sample standard deviation over three independently sampled subsets.}
\label{tab:calibration_size}

\resizebox{0.88\textwidth}{!}{%
\begin{tabular}{l|ccc|cc}
\toprule
\textbf{Calibration Size}
& \multicolumn{3}{c|}{\textbf{Benchmarks}}
& \multicolumn{2}{c}{\textbf{Average}} \\

& \textbf{GSM8K}
& \textbf{MATH500}
& \textbf{HumanEval}
& \textbf{Acc}
& \textbf{NFE} \\



\midrule

100
& 73.24 $\pm$ 0.13 & 31.00 $\pm$ 1.25 & 37.20 $\pm$ 1.06
& 47.14 $\pm$ 0.79 & 71.65 $\pm$ 1.16 \\

200
& 72.88 $\pm$ 0.49 & 31.33 $\pm$ 0.83 & 35.98 $\pm$ 0.61
& 46.73 $\pm$ 0.47 & 71.41 $\pm$ 1.65 \\

500
& 73.14 $\pm$ 0.91 & 31.33 $\pm$ 1.33 & 36.99 $\pm$ 0.93
& 47.15 $\pm$ 1.00 & 71.24 $\pm$ 0.72 \\

1,000
& 72.50 $\pm$ 0.63 & 31.87 $\pm$ 0.64 & 37.20 $\pm$ 1.22
& 47.19 $\pm$ 0.39 & 70.07 $\pm$ 0.39 \\

2,000
& 72.76 $\pm$ 0.18 & 32.00 $\pm$ 0.40 & 36.99 $\pm$ 1.27
& 47.25 $\pm$ 0.57 & 69.75 $\pm$ 0.56 \\

5,000
& 73.24 & 32.20 & 37.80
& 47.75 & 69.14 \\

\bottomrule
\end{tabular}%
}
\end{table}

To further understand the effect of calibration size, we examine token coverage. Increasing the calibration size from 500 to 5,000 increases the number of valid token thresholds from 410 to 1,453, while candidate-token probability mass coverage increases from 92.93\% to 98.22\%. This suggests that larger calibration sets improve token coverage and threshold estimation, primarily benefiting decoding efficiency rather than task accuracy.

\begin{table}[th]

\caption{Ablation over the empirical consistency target $\rho$ and maximum
threshold. Relaxing the consistency target increases speedup but may reduce
generation accuracy.}

\label{tab:ablation_rho_threshold}

\centering

\resizebox{0.70\columnwidth}{!}{
\begin{tabular}{c|cc|cc}
\toprule
\multirow{2}{*}{\textbf{Consistency Target $\rho$}}
& \multicolumn{2}{c|}{\textbf{Max Threshold = 0.8}}
& \multicolumn{2}{c}{\textbf{Max Threshold = 0.9}} \\
& \textbf{Avg Acc} & \textbf{SpeedUp}
& \textbf{Avg Acc} & \textbf{SpeedUp} \\
\midrule

1.000
& 47.7 & 3.69
& 47.8 & 3.35 \\

0.995
& 47.7 & 3.91
& 48.0 & 3.73 \\

0.990
& 46.2 & 4.40
& 46.9 & 4.28 \\

\bottomrule
\end{tabular}
}

\end{table}

\paragraph{Empirical Consistency Target.}
We conduct ablations on the empirical consistency target $\rho$ using
LLaDA-8B-Instruct, evaluating
$\rho \in \{1.0, 0.995, 0.990\}$ as shown in Table~\ref{tab:ablation_rho_threshold}.
A relaxed target of $\rho=0.990$ yields higher speedup but reduces accuracy,
while a stricter target of $\rho=1.0$ provides no further accuracy gain and
reduces speedup. Overall, $\rho=0.995$ provides the best observed balance
between accuracy and efficiency.

The remaining hyperparameters, $N_{\min}$ and $A_{\min}$, are minimum-support
constraints used to avoid noisy estimates for rare tokens. They only determine
whether a token has sufficient calibration data to use a token-specific
threshold; otherwise, the default global threshold is used. We fix
$N_{\min}=200$ and $A_{\min}=100$ in all experiments without further tuning.

\subsection{Analysis}
\label{sec:analysis}
\paragraph{Few-shot generalization.}
We further evaluate whether thresholds calibrated from zero-shot traces transfer
to a different prompting format. We directly apply the same threshold table to
3-shot MATH500 without recalibration. As shown in Figure~\ref{fig:math500_3shot_pareto},
TELL retains a better speed--quality trade-off than fixed-threshold APD,
showing that the calibrated thresholds can transfer across prompting settings.

\paragraph{Cross-domain generalization.}
We evaluate TELL on four additional benchmarks: IFEval~\citep{zhou2023instructionfollowingevaluationlargelanguage} for instruction following, ARC-Challenge~\citep{clark2018thinksolvedquestionanswering} for knowledge reasoning, XSum~\citep{narayan2018dontdetailsjustsummary} for summarization, and the Chinese subset of MGSM~\citep{shi2022languagemodelsmultilingualchainofthought} for Chinese mathematical reasoning. We use Minerva-Math or ACE-Code~\citep{zeng2025acecoderacingcoderrl} calibration data without task-specific or language-specific recalibration. As shown in Table~\ref{tab:ood_generalization}, both calibration sources maintain comparable task performance while consistently reducing NFE compared with fixed-threshold APD. These results demonstrate that a single calibration source can generalize across diverse tasks and languages.

\begin{table*}[t]
\caption{Cross-domain and cross-lingual evaluation without task-specific recalibration. IFEval reports instruction-level and prompt-level strict accuracy; ARC-Challenge reports accuracy; XSum reports ROUGE-1 and ROUGE-2; MGSM-Chinese reports exact match (EM).}
\label{tab:ood_generalization}

\begin{center}
\resizebox{0.98\textwidth}{!}{%
\begin{tabular}{l|ccc|cc|ccc|cc}
\toprule
\textbf{Calibration Data}
& \multicolumn{3}{c|}{\textbf{IFEval}}
& \multicolumn{2}{c|}{\textbf{ARC-Challenge}}
& \multicolumn{3}{c|}{\textbf{XSum}}
& \multicolumn{2}{c}{\textbf{MGSM-Chinese}} \\

& \textbf{Inst. Acc.}
& \textbf{Prompt Acc.}
& \textbf{NFE}
& \textbf{Acc.}
& \textbf{NFE}
& \textbf{R-1}
& \textbf{R-2}
& \textbf{NFE}
& \textbf{EM}
& \textbf{NFE} \\
\midrule

Standard decoding
& 66.79 & 57.49 & 256.00
& 84.64 & 256.00
& 29.95 & 8.80 & 256.00
& 67.20 & 256.00 \\

Fixed APD (0.90)
& 66.79 & 57.49 & 137.46
& 84.64 & 13.57
& 29.93 & 8.79 & 46.75
& 67.60 & 82.43 \\

\midrule

TELL (ACE-Code)
& 66.55 & 57.30 & 126.57
& 84.39 & 9.76
& 29.83 & 8.96 & 36.14
& 67.60 & 74.94 \\

TELL (Minerva-Math)
& 67.03 & 57.86 & 124.62
& 84.56 & 10.12
& 29.88 & 8.98 & 35.81
& 68.00 & 73.63 \\

\bottomrule
\end{tabular}%
}
\end{center}
\end{table*}

\paragraph{Inference configurations generalization.}
We further investigate the transferability of TELL across different inference configurations and model variants, including changes in generation length, block size, prompting format, and INT8 quantization. Our results show that the same calibration table remains effective across these inference-time changes, while substantial model modifications, such as GRPO fine-tuning, may require recalibration. Detailed results are provided in Appendix~\ref{sec:configuration_transfer}.

\paragraph{Decoding path visualization.}

\begin{figure}[ht]
    \centering
    \includegraphics[width=0.90\columnwidth]{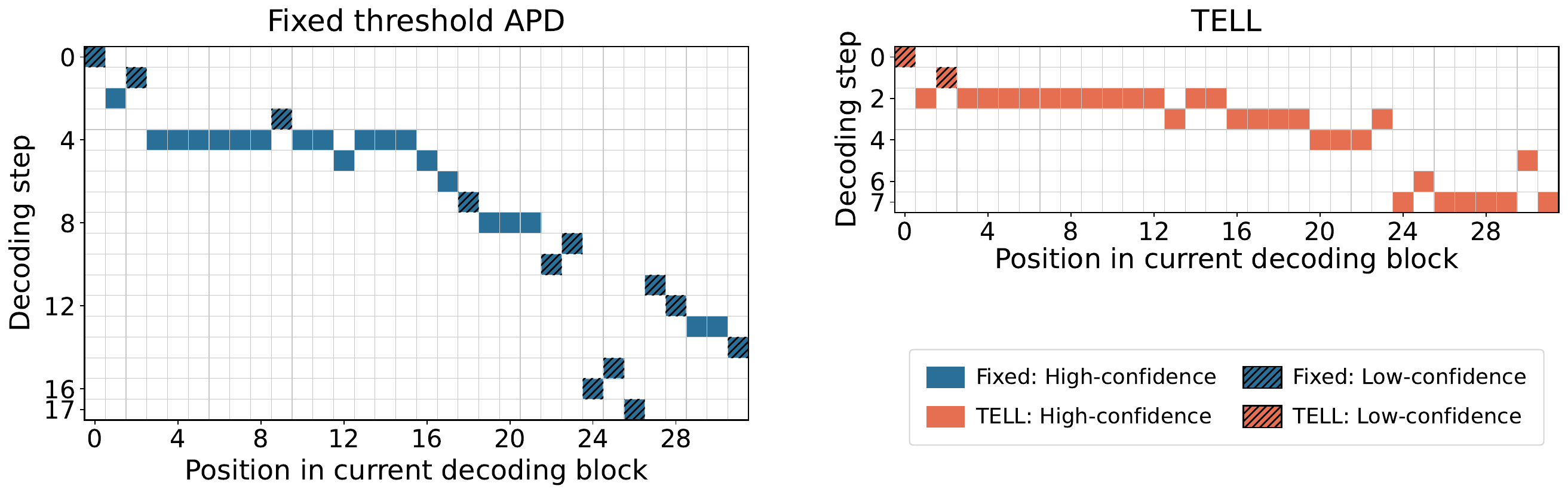}
    \caption{
    Decoding path comparison between fixed-threshold APD and \method{} on the same example. Each cell denotes a token committed at a specific decoding step and block position.
    }
    \label{fig:decoding_path}
\end{figure}

We compare fixed-threshold APD and \method{} on one example to illustrate their
decoding behavior. Fixed-threshold APD is delayed by a few low-confidence tokens,
leading to more single-token steps. In contrast, \method{} reduces low confidence single-token
steps from 12 to 2 (\textbf{$-83\%$}) and total decoding steps from 18 to 8
(\textbf{$-56\%$}). The visualization is shown in
Figure~\ref{fig:decoding_path}.

\paragraph{Plug-and-play integration.}
We evaluate the compatibility of \method{} by integrating it
into two existing decoding frameworks, SOAR~\citep{cao2026search}
and Dynamic-dLLM~\citep{wu2026dynamic}. While the former replaces the global APD threshold
with token-specific thresholds, the latter combines offline calibration with online adaptive thresholding. Both integrations require minimal changes and improve the accuracy--efficiency trade-off. Detailed
results are provided in Appendix~\ref{app:soar_integration}
and Appendix~\ref{app:dynamic_dllm_integration}.

\paragraph{Decoding behavior analysis.}
Compared with fixed-threshold APD, TELL diverges more from the standard
decoding trajectory while maintaining comparable task performance. Calibrated
thresholds are also widely used during inference, covering about 86\% of
candidate predictions on GSM8K, rather than acting as a minor correction to the
global threshold. See Appendix~\ref{appendix:additional_analysis} for details.

\section{Conclusion}

We propose TELL, a simple and interpretable token-level threshold calibration
method for adaptive parallel decoding in diffusion language models. By
exploiting token-dependent confidence final-consistency relationships, TELL
estimates token-specific thresholds from offline denoising traces and applies
them through a lightweight lookup during inference. This enables more
fine-grained token commitment decisions and improves the speed--quality
trade-off without additional training or model forward passes. Experiments
across two DLM backbones and multiple reasoning and code-generation benchmarks
show lower decoding cost while maintaining comparable task performance. Overall,
our results demonstrate that offline token-level threshold calibration is a
simple and effective approach to improving DLM inference efficiency.

\subsection*{AI use statement}
In this work, we used generative AI tools for manuscript editing, language
polishing, drafting the acknowledgments, \LaTeX{} formatting, and compilation
and layout checks. We did not use generative AI tools for proposing or refining
hypotheses, developing conceptual frameworks, designing or giving feedback on
the methodology or experiments, implementing methods, cleaning or reformatting
datasets, or interpreting results. Generating synthetic datasets, formulating or
proving mathematical claims, translation, and qualitative or thematic analysis
are not applicable to this work. All AI-assisted revisions were reviewed by the
authors, who take full responsibility for the content of this work.

\subsection*{Ethics statement}

This work studies inference acceleration for diffusion language models and does
not involve human subjects, private user data, or the collection of sensitive
information. All experiments are conducted on publicly available benchmarks
and existing pretrained language models. We do not identify additional ethical
concerns specific to this work beyond those generally associated with the use
and deployment of large language models.

\subsubsection*{Acknowledgments}
We acknowledge the EuroHPC Joint Undertaking for awarding this project access to the EuroHPC supercomputer LEONARDO, hosted by CINECA (Italy) and the LEONARDO consortium, through a EuroHPC Development Access call (project EHPC-DEV-2026D05-236, PI: Dr Lu Yin). We also acknowledge the University of Surrey for providing access to the AISURREY GPU computing resources. Mingyu Cao is supported by the China Scholarship Council (CSC) under Grant No.~202508440091.



\bibliography{iclr2027_conference}
\bibliographystyle{iclr2027_conference}

\clearpage

\appendix

\setcounter{table}{0}
\setcounter{figure}{0}
\setcounter{algorithm}{0}

\renewcommand{\thetable}{A\arabic{table}}
\renewcommand{\theHtable}{appendix.\arabic{table}}
\renewcommand{\thefigure}{A\arabic{figure}}
\renewcommand{\thealgorithm}{A\arabic{algorithm}}

\section{Calibration Data Experiments}
\label{app:calibration_experiments}

In the main paper, we use offline calibrated thresholds to improve adaptive parallel decoding. 
Since these thresholds are estimated from a calibration set, an important question is how the choice of calibration data affects the resulting decoding behavior. 
Our goal is to obtain a single threshold table that generalizes across benchmarks, rather than calibrating separate thresholds for each evaluation task. 
We therefore study two questions:
\begin{itemize}
    \item \textbf{Cross-domain transferability:} Can thresholds calibrated on one domain transfer to other benchmarks?
    \item \textbf{Mixed-domain calibration:} Does combining multiple domains lead to better calibration than using a single domain?
\end{itemize}

\begin{table}[h]
\caption{Cross-domain calibration evaluation on LLaDA-8B-Instruct.
We calibrate token-level thresholds using training data from different domains
and evaluate the resulting thresholds on GSM8K, MATH500, and HumanEval.
The default threshold and maximum threshold are both set to $0.9$.}
\label{tab:cross_domain_calibration}

\begin{center}
\setlength{\tabcolsep}{4pt}

\resizebox{\textwidth}{!}{%
\begin{tabular}{l|ccc|ccc|ccc|ccc}
\toprule
Calibration Data
& \multicolumn{3}{c|}{GSM8K}
& \multicolumn{3}{c|}{MATH500}
& \multicolumn{3}{c|}{HumanEval}
& \multicolumn{3}{c}{Average} \\

& Acc & NFE & SpeedUp
& Acc & NFE & SpeedUp
& Acc & NFE & SpeedUp
& Acc & NFE & SpeedUp \\
\midrule

Standard decoding
& 72.9 & 256.0 & x1.00
& 32.4 & 256.0 & x1.00
& 38.4 & 256.0 & x1.00
& 47.9 & 256.0 & x1.00 \\

\midrule

GSM8K
& 72.3 & 60.6 & x4.22
& 33.8 & 88.8 & x2.88
& 36.6 & 77.3 & x3.31
& 47.6 & 75.6 & x3.39 \\

Minerva-Math
& 72.1 & 56.4 & x4.54
& 33.4 & 82.5 & x3.10
& 38.4 & 66.9 & x3.83
& 48.0 & 68.6 & x3.73 \\

ACE-Code
& 72.2 & 63.3 & x4.04
& 33.8 & 90.2 & x2.84
& 38.4 & 67.0 & x3.82
& 48.1 & 73.5 & x3.48 \\

\bottomrule
\end{tabular}%
}

\end{center}
\end{table}

\subsection{Cross-Domain Calibration Evaluation}
\label{app:cross_domain_calibration}

We first evaluate whether thresholds calibrated from one domain can transfer to other benchmarks. Specifically, we use \textbf{training data} from GSM8K, Minerva-Math, and ACE-Code to independently estimate token-specific thresholds. To ensure a strict separation between calibration and evaluation, we remove all examples that overlap with the GSM8K, MATH500, or HumanEval evaluation sets before calibration. We then evaluate each resulting threshold table on GSM8K, MATH500, and HumanEval.
For all experiments, both the default threshold and maximum threshold are set to $0.9$. 
We use LLaDA-8B-Instruct as the backbone model, and keep all other inference and evaluation settings the same as in the main experiments.

As shown in Table~\ref{tab:cross_domain_calibration}, all calibrated variants substantially reduce NFE compared with standard decoding, showing that offline token-level threshold calibration consistently improves decoding efficiency. 
More importantly, we find that \textbf{calibration is not strictly domain-specific}: using the training data from the corresponding benchmark does not always produce the best result. 
For example, GSM8K-calibrated thresholds perform well on GSM8K, but do not achieve the best average performance across benchmarks. 
In contrast, Minerva-Math calibration achieves the lowest average NFE and the best average speedup, while ACE-Code calibration achieves the highest average accuracy. 
These results suggest that \textbf{token-level calibration can transfer across benchmarks}, and that calibration quality depends not only on domain matching but also on the statistical quality of the calibration traces.

\subsection{Calibration Data Choice}
\label{app:mixed_domain_calibration}

\begin{table}[t]
\caption{Calibration data choice analysis on LLaDA-8B-Instruct.
We compare single-domain calibration using Minerva-Math training data with mixed-domain
calibration using GSM8K, Minerva-Math, and ACE-Code.
All inference and evaluation settings are the same as in the main experiments,
except for the calibration data used to estimate token-level thresholds.}
\label{tab:calibration_data_choice}

\begin{center}
\setlength{\tabcolsep}{3.5pt}

\resizebox{\textwidth}{!}{%
\begin{tabular}{l|ccc|ccc|ccc|ccc}
\toprule
Default Threshold
& \multicolumn{3}{c|}{GSM8K}
& \multicolumn{3}{c|}{MATH500}
& \multicolumn{3}{c|}{HumanEval}
& \multicolumn{3}{c}{Average} \\

& Acc & NFE & SpeedUp
& Acc & NFE & SpeedUp
& Acc & NFE & SpeedUp
& Acc & NFE & SpeedUp \\
\midrule

Standard decoding
& 72.9 & 256.0 & x1.00
& 32.4 & 256.0 & x1.00
& 38.4 & 256.0 & x1.00
& 47.9 & 256.0 & x1.00 \\

\midrule
\multicolumn{13}{c}{\textbf{Fixed threshold APD}} \\
\midrule

Max threshold 0.70
& 71.7 & 48.7 & x5.26
& 32.8 & 73.2 & x3.50
& 34.2 & 58.3 & x4.39
& 46.2 & 60.1 & x4.26 \\

Max threshold 0.75
& 72.7 & 54.2 & x4.72
& 32.6 & 79.8 & x3.21
& 34.8 & 67.0 & x3.82
& 46.7 & 67.0 & x3.82 \\

Max threshold 0.80
& 73.0 & 60.6 & x4.22
& 33.2 & 87.8 & x2.92
& 37.0 & 76.5 & x3.35
& 47.7 & 75.0 & x3.41 \\

Max threshold 0.85
& 72.9 & 68.4 & x3.74
& 32.8 & 96.7 & x2.65
& 39.0 & 87.2 & x2.94
& 48.2 & 84.1 & x3.04 \\

Max threshold 0.90
& 72.9 & 77.5 & x3.30
& 32.4 & 106.0 & x2.42
& 37.8 & 100.7 & x2.54
& 47.7 & 94.7 & x2.70 \\

Max threshold 0.95
& 72.9 & 93.6 & x2.74
& 33.0 & 122.0 & x2.10
& 38.4 & 122.4 & x2.09
& 48.1 & 112.7 & x2.27 \\

\midrule
\multicolumn{13}{c}{
\textbf{\method{} Single-domain calibration: Minerva-Math}
} \\
\midrule

Max threshold 0.70
& 71.4 & 47.0 & x5.45
& 31.6 & 71.7 & x3.57
& 34.2 & 54.4 & x4.71
& 45.7 & 57.7 & x4.44 \\

Max threshold 0.75
& 72.3 & 50.7 & x5.05
& 33.6 & 76.7 & x3.34
& 34.8 & 59.2 & x4.32
& 46.9 & 62.2 & x4.12 \\

Max threshold 0.80
& 72.3 & 53.8 & x4.76
& 33.2 & 80.7 & x3.17
& 37.6 & 62.1 & x4.12
& 47.7 & 65.5 & x3.91 \\

Max threshold 0.85
& 72.4 & 55.3 & x4.63
& 33.2 & 81.9 & x3.13
& 39.0 & 64.4 & x3.98
& 48.2 & 67.2 & x3.81 \\

Max threshold 0.90
& 72.1 & 56.4 & x4.54
& 33.4 & 82.5 & x3.10
& 38.4 & 66.9 & x3.83
& 48.0 & 68.6 & x3.73 \\

Max threshold 0.95
& 72.5 & 58.0 & x4.41
& 33.2 & 83.1 & x3.08
& 38.4 & 70.1 & x3.65
& 48.0 & 70.4 & x3.64 \\

\midrule
\multicolumn{13}{c}{
\textbf{\method{} Mixed-domain calibration:
GSM8K + Minerva-Math + ACE-Code}
} \\
\midrule

Max threshold 0.70
& 71.8 & 48.0 & x5.33
& 32.4 & 72.2 & x3.55
& 34.2 & 55.4 & x4.62
& 46.1 & 58.5 & x4.37 \\

Max threshold 0.75
& 72.6 & 53.0 & x4.83
& 34.0 & 77.8 & x3.29
& 34.8 & 60.9 & x4.20
& 47.1 & 63.9 & x4.01 \\

Max threshold 0.80
& 72.3 & 58.0 & x4.41
& 33.2 & 83.5 & x3.07
& 37.8 & 66.1 & x3.87
& 47.8 & 69.2 & x3.70 \\

Max threshold 0.85
& 72.4 & 59.9 & x4.27
& 33.4 & 85.4 & x3.00
& 37.8 & 68.4 & x3.74
& 47.9 & 71.2 & x3.59 \\

Max threshold 0.90
& 72.3 & 60.4 & x4.24
& 33.4 & 85.9 & x2.98
& 38.4 & 68.8 & x3.72
& 48.0 & 71.7 & x3.57 \\

Max threshold 0.95
& 72.3 & 60.8 & x4.21
& 33.4 & 86.3 & x2.97
& 38.4 & 69.3 & x3.69
& 48.0 & 72.1 & x3.55 \\

\bottomrule
\end{tabular}%
}

\end{center}
\end{table}

We next compare different strategies for constructing the calibration set. 
The goal is to understand whether adding more diverse calibration data improves the learned token-level thresholds.

We consider two calibration strategies. 
The \textbf{single-domain} strategy uses 5,000 Minerva-Math training examples, which achieves the strongest overall speed-quality trade-off in Section~\ref{app:cross_domain_calibration}. 
The \textbf{mixed-domain} strategy combines 5,000 GSM8K examples, 5,000 Minerva-Math examples, and 5,000 ACE-Code examples, and estimates thresholds using the same empirical consistency procedure as in the main paper.

We conduct this analysis on LLaDA-8B-Instruct. 
Except for the calibration data used to estimate thresholds, all inference and evaluation settings are identical to the main experiments. 
Table~\ref{tab:calibration_data_choice} compares single-domain and mixed-domain calibration under different maximum threshold values.

The results show that mixed-domain calibration does not consistently outperform single-domain calibration. 
Although mixed-domain calibration uses more diverse data, it often requires higher NFE and achieves lower speedup than Minerva-Math calibration. 
For example, at maximum threshold $0.90$, mixed-domain calibration obtains comparable average accuracy, but increases average NFE from $68.6$ to $71.7$ and reduces speedup from $3.73\times$ to $3.57\times$. 
Across most threshold settings, Minerva-Math calibration provides a stronger speed-quality trade-off, especially in decoding efficiency.

Overall, these results indicate that \textbf{calibration data quality and distributional alignment are more important than simply mixing more domains}. 
While token-level calibration can transfer across benchmarks, the calibration set should be chosen carefully. 
Therefore, for LLaDA-8B-Instruct, we report the main results using thresholds calibrated on Minerva-Math, which provides the best overall speed-quality trade-off among the calibration settings we studied.

\section{Evaluation across Models and Acceleration Methods}

\subsection{Evaluation on Dream-7B-Base}
\label{app:dream7b_results}

\begin{table}[t]
\caption{Results on Dream-7B-Base.
We compare fixed-threshold APD and \method{} using mixed-domain calibrated thresholds.
We report accuracy, number of function evaluations (NFE), and NFE-based speedup.
The final-consistency criterion is set to $\rho=0.995$, and the number in parentheses denotes the maximum threshold.}
\label{tab:dream_results}

\begin{center}
\setlength{\tabcolsep}{3.8pt}

\resizebox{\textwidth}{!}{%
\begin{tabular}{l|ccc|ccc|ccc|ccc}
\toprule
Method
& \multicolumn{3}{c|}{GSM8K}
& \multicolumn{3}{c|}{MATH500}
& \multicolumn{3}{c|}{HumanEval}
& \multicolumn{3}{c}{Average} \\

& Acc & NFE & SpeedUp
& Acc & NFE & SpeedUp
& Acc & NFE & SpeedUp
& Acc & NFE & SpeedUp \\
\midrule

Standard decoding
& 76.8 & 256.0 & x1.00
& 38.2 & 256.0 & x1.00
& 54.3 & 256.0 & x1.00
& 56.4 & 256.0 & x1.00 \\

\midrule
\multicolumn{13}{c}{\textbf{Fixed threshold APD}} \\
\midrule

Fixed APD (0.70)
& 74.3 & 127.2 & x2.01
& 35.0 & 70.9 & x3.61
& 49.4 & 104.4 & x2.45
& 52.9 & 100.8 & x2.54 \\

Fixed APD (0.75)
& 75.3 & 132.6 & x1.93
& 35.6 & 76.8 & x3.33
& 51.2 & 110.4 & x2.32
& 54.0 & 106.6 & x2.40 \\

Fixed APD (0.80)
& 75.6 & 139.1 & x1.84
& 36.8 & 83.3 & x3.07
& 51.2 & 118.3 & x2.16
& 54.5 & 113.6 & x2.25 \\

Fixed APD (0.85)
& 76.0 & 147.2 & x1.74
& 38.2 & 91.7 & x2.79
& 52.4 & 125.6 & x2.04
& 55.5 & 121.5 & x2.11 \\

Fixed APD (0.90)
& 76.7 & 154.5 & x1.66
& 38.8 & 100.7 & x2.54
& 53.6 & 136.0 & x1.88
& 56.4 & 130.4 & x1.96 \\

Fixed APD (0.95)
& 76.6 & 167.5 & x1.53
& 38.0 & 115.8 & x2.21
& 54.3 & 150.5 & x1.70
& 56.3 & 144.6 & x1.77 \\

\midrule
\multicolumn{13}{c}{\textbf{\method{}}} \\
\midrule

\method{} (0.70)
& 74.1 & 122.7 & x2.09
& 34.6 & 68.9 & x3.72
& 48.7 & 102.3 & x2.50
& 52.5 & 98.0 & x2.61 \\

\method{} (0.75)
& 74.7 & 125.8 & x2.03
& 36.0 & 72.1 & x3.55
& 51.8 & 106.2 & x2.41
& 54.2 & 101.4 & x2.53 \\

\method{} (0.80)
& 75.5 & 127.9 & x2.00
& 36.8 & 73.9 & x3.46
& 53.0 & 108.3 & x2.36
& 55.1 & 103.4 & x2.48 \\

\method{} (0.85)
& 75.4 & 129.1 & x1.98
& 36.8 & 74.6 & x3.43
& 53.7 & 110.6 & x2.31
& 55.3 & 104.8 & x2.44 \\

\method{} (0.90)
& 75.6 & 129.7 & x1.97
& 37.0 & 75.1 & x3.41
& 54.3 & 111.4 & x2.30
& 55.6 & 105.4 & x2.43 \\

\method{} (0.95)
& 75.7 & 130.7 & x1.96
& 37.2 & 75.3 & x3.40
& 53.7 & 112.3 & x2.28
& 55.5 & 106.1 & x2.41 \\

\bottomrule
\end{tabular}%
}

\end{center}
\end{table}

To verify the general applicability of token-level calibration beyond LLaDA, we further evaluate TELL on Dream-7B-Base. 
We also find that the choice of calibration data differs across backbones: unlike LLaDA, Dream benefits more from mixed-domain calibration than from single-domain calibration. 
This suggests that token-level confidence distributions can be backbone-dependent, potentially due to differences in pretraining data, training objectives, or denoising schedules.

As shown in Table~\ref{tab:dream_results}, TELL also improves the speed-quality trade-off on Dream-7B-Base compared with fixed-threshold APD. 
We note that TELL shows a clear accuracy drop on GSM8K compared with standard decoding, especially under lower maximum thresholds. 
However, this drop is mainly caused by more aggressive parallel commitment, and similar trade-offs are also observed for fixed-threshold APD at comparable speedup levels. 
More importantly, when comparing TELL with fixed-threshold APD under similar NFE or speedup, TELL generally achieves a better speed-quality trade-off. 
For example, TELL at a maximum threshold of 0.90 achieves an average
accuracy of 55.6 with 105.4 NFE, while fixed-threshold APD at 0.85 achieves
a comparable accuracy of 55.5 with 121.5 NFE.
These results support our main claim: offline token-level calibration can further improve adaptive parallel decoding beyond global fixed thresholds, while maintaining a better speed-quality trade-off.

\subsection{Plug-and-Play Integration with SOAR}
\label{app:soar_integration}

\begin{table}[t]
\caption{
Plug-and-play integration of \method{} with SOAR on LLaDA-8B-Instruct.
We replace only the global threshold in SOAR's adaptive parallel decoding branch
with token-specific thresholds from \method{}.
}
\label{tab:soar_tcapd}

\begin{center}

\resizebox{\textwidth}{!}{%
\begin{tabular}{l|ccc|ccc|ccc|ccc}
\toprule
Method
& \multicolumn{3}{c|}{GSM8K}
& \multicolumn{3}{c|}{MATH500}
& \multicolumn{3}{c|}{HumanEval}
& \multicolumn{3}{c}{Average} \\

& Acc
& NFE
& SpeedUp
& Acc
& NFE
& SpeedUp
& Acc
& NFE
& SpeedUp
& Acc
& NFE
& SpeedUp \\
\midrule

Standard decoding
& 72.9 & 256.0 & $\times$1.00
& 32.4 & 256.0 & $\times$1.00
& 38.4 & 256.0 & $\times$1.00
& 47.9 & 256.0 & $\times$1.00 \\

\midrule

SOAR
& 73.9 & 71.6 & $\times$3.58
& 35.0 & 98.7 & $\times$2.59
& 38.2 & 90.0 & $\times$2.84
& 49.0 & 86.8 & $\times$2.95 \\

SOAR + \method{}
& 73.4 & 53.6 & $\times$4.78
& 33.4 & 77.5 & $\times$3.30
& 39.0 & 62.9 & $\times$4.07
& 48.6 & 64.7 & $\times$3.96 \\

\bottomrule
\end{tabular}%
}

\end{center}
\end{table}

To examine whether \method{} can be used beyond standard adaptive parallel
decoding, we integrate it with SOAR~\citep{cao2026search}.
SOAR combines adaptive parallel decoding with Position Beam Search (PBS):
when sufficiently confident positions are available, they are decoded in
parallel; otherwise, SOAR switches to PBS to explore alternative decoding
positions.

The integration is simple. We leave the PBS branch and the remaining SOAR
decoding procedure unchanged, and only replace the global confidence threshold
in its parallel decoding branch with our token-specific thresholds. Specifically,
the original parallel-decoding rule
\[
    \mathcal{I}_t = \{i : c_{t,i} > \tau\}
\]
is replaced by
\[
    \mathcal{I}_t = \{i : c_{t,i} > \tau_{\hat v_{t,i}}\},
\]
where $\tau_{\hat v_{t,i}}$ is obtained from the offline calibration table.
Thus, \method{} can be incorporated into SOAR through a simple threshold
lookup without modifying its search mechanism or introducing additional model
forward passes.

As shown in Table~\ref{tab:soar_tcapd}, SOAR improves average accuracy over
standard decoding from 47.9 to 49.0 while achieving a $2.95\times$ NFE
speedup. Adding \method{} further reduces the average NFE from 86.77 to 64.67,
increasing the speedup to $3.96\times$, while still achieving higher average
accuracy than standard decoding. These results demonstrate
that token-level calibration can serve as a plug-and-play component for more
general APD-based decoding strategies.

\subsection{Plug-and-Play Integration with Dynamic-dLLM}
\label{app:dynamic_dllm_integration}

\begin{table}[t]
\caption{
Plug-and-play integration of \method{} with Dynamic-dLLM on LLaDA-8B-Instruct.
We combine token-specific thresholds from \method{} with online adaptive
threshold adjustments in Dynamic-dLLM.
}
\label{tab:dynamic_dllm_tcapd}

\begin{center}

\resizebox{\textwidth}{!}{%
\begin{tabular}{l|ccc|ccc|ccc|ccc}
\toprule
Method
& \multicolumn{3}{c|}{GSM8K}
& \multicolumn{3}{c|}{MATH500}
& \multicolumn{3}{c|}{HumanEval}
& \multicolumn{3}{c}{Average} \\

& Acc
& NFE
& SpeedUp
& Acc
& NFE
& SpeedUp
& Acc
& NFE
& SpeedUp
& Acc
& NFE
& SpeedUp \\
\midrule

\method{}
& 73.24 & 57.17 & $\times$4.48
& 32.20 & 83.10 & $\times$3.08
& 37.80 & 67.13 & $\times$3.81
& 47.75 & 69.14 & $\times$3.70 \\

Dynamic-dLLM
& 73.09 & 76.82 & $\times$3.33
& 32.00 & 104.96 & $\times$2.44
& 37.20 & 97.48 & $\times$2.63
& 47.43 & 93.09 & $\times$2.75 \\

+ \method{}
& 73.31 & 56.79 & $\times$4.51
& 32.40 & 82.44 & $\times$3.11
& 37.80 & 66.49 & $\times$3.85
& 47.84 & 68.57 & $\times$3.73 \\

\bottomrule
\end{tabular}%
}

\end{center}
\end{table}

To further examine whether \method{} can be integrated with online adaptive
thresholding, we combine it with the adaptive parallel decoding mechanism
of Dynamic-dLLM \citep{wu2026dynamic}.

The integration uses the token-specific threshold from \method{} as the
base threshold and applies an online correction at each denoising step.
Specifically, the threshold at each position is adjusted using two signals:
the second-highest predicted probability and the temporal consistency
between consecutive prediction distributions:

\[
\tau_i^t = \tau_{\mathrm{TC}}(\hat{x}_i^t) + \Delta_i^t,
\]

\[
\Delta_i^t =
\Delta_i^{t+1}
-\alpha(1-p_{i,\mathrm{2nd}}^t)
+\beta\left(1-\cos(p_i^t,p_i^{t+1})\right),
\]

where $p_{i,\mathrm{2nd}}^t$ is the second-highest predicted probability,
and the cosine similarity measures the consistency between prediction
distributions at consecutive denoising steps. We set
$\alpha=0.001$ and $\beta=0.0008$.

This integration combines offline token-level calibration with online
prediction adaptation. The original Dynamic-dLLM decoding procedure
remains unchanged apart from the threshold adjustment. Moreover, it
reuses the probability distributions already produced during denoising,
without introducing additional model forward passes or a separate
prediction module.

\rebuttaltext{As shown in Table~\ref{tab:dynamic_dllm_tcapd}, combining Dynamic-dLLM
with \method{} improves average accuracy from 47.43 to 47.84 while
reducing average NFE from 93.09 to 68.57, increasing the speedup from
$2.75\times$ to $3.73\times$. The combined method also slightly improves
both average accuracy and inference efficiency over standalone
\method{}. We further examine tokens using the default fallback threshold of
\method{}. Among 4,387 such committed tokens, 3,015 (68.7\%) are
committed through parallel decoding. This suggests that online
adaptation can help alleviate the conservative fallback behavior
for rare or unseen tokens. These results demonstrate that \method{} can be incorporated into
online adaptive decoding through a simple threshold adjustment,
providing a complementary approach to offline token-level calibration.}

\section{Experimental Details}
\label{app:experimental_details}

\subsection{Experimental Setup}

We evaluate TELL on two diffusion language model backbones, LLaDA-8B-Instruct and Dream-7B-Base. 
For LLaDA-8B-Instruct, we use zero-shot evaluation on all benchmarks. 
For Dream-7B-Base, we use zero-shot evaluation on HumanEval and 3-shot evaluation on GSM8K and MATH500. 
Main experiments are conducted on GSM8K, MATH500, and HumanEval.

Unless otherwise specified, all methods use block-wise diffusion decoding with maximum generation length $256$ and block size $32$. 
We evaluate all methods under the same benchmark protocol and report accuracy, number of function evaluations (NFE), and NFE-based speedup. 
We use NFE as the primary efficiency metric because it measures the number of model forward calls and is less affected by hardware-specific runtime variation than wall-clock time or tokens-per-second. 
We disable KV-cache for all methods to isolate the effect of the token commitment policy.

All reported results are from a single evaluation run. 
This is because our experiments focus on deterministic inference under fixed decoding settings, where accuracy and NFE are not expected to vary substantially across random seeds. 
In contrast, hardware-dependent metrics such as wall-clock time can fluctuate due to system-level factors. 
Therefore, we mainly rely on NFE-based speedup for efficiency comparison.

\textbf{Hardware note:} the main experiments in this paper are conducted on standard 80GB A100 GPUs, with the exception of some additional experiments conducted on specially configured 64GB A100 GPUs due to computational resource constraints. Hardware differences may lead to slight variations in some baseline results. However, we ensure that all results within the same table are obtained using the same GPU configuration.

The tables reporting results obtained on 64GB A100 GPUs are listed below:
\begin{itemize}
    \item Main paper: Tables~\ref{tab:calibration_size} and~\ref{tab:ood_generalization}.
    \item Appendix: Tables~\ref{tab:dynamic_dllm_tcapd}, \ref{tab:trajectory_shift}, \ref{tab:heldout_consistency}, \ref{tab:wilson_threshold_stats}, \ref{tab:wilson_downstream}, \ref{tab:matched_nfe}, and~\ref{tab:configuration_transfer}.
\end{itemize}

\subsection{Hyperparameters}

\begin{table}[ht]
\caption{Main hyperparameters used in our experiments.}
\label{tab:hyperparameters}

\centering
\setlength{\tabcolsep}{8pt}
\begin{tabular}{ll}
\toprule
Hyperparameter & Value \\
\midrule
Maximum generation length & 256 \\
Block size & 32 \\
Final-consistency criterion target $\rho$ & 0.995 \\
Minimum token observations $N_{\min}$ & 200 \\
Minimum accepted observations $A_{\min}$ & 100 \\
Default threshold for ablation $\tau_{\mathrm{default}}$ & 0.9 \\

\bottomrule
\end{tabular}

\end{table}

Table~\ref{tab:hyperparameters} summarizes the main hyperparameters used in our experiments. 
For TELL, the final-consistency criterion target is set to $\rho=0.995$ by default, based on the ablation study in the main paper. 
We use $N_{\min}=200$ and $A_{\min}=100$ as support constraints to avoid unstable threshold estimates for rare tokens or thresholds with insufficient calibration samples. 
Unless otherwise specified, the default threshold is set to $0.9$.

\subsection{Baseline Implementation Details}

We compare TELL with standard decoding, fixed-threshold APD, and existing acceleration methods for DLMs. 
All baselines, including WINO, Prophet, Dynamic-dLLM, OSDT, and Learn2PD, are evaluated using their official codebases. 
For fair comparison, we unify the inference setting across methods whenever applicable: all methods are evaluated with block-wise diffusion decoding, maximum generation length $256$, and block size $32$.

Standard decoding performs the full block-wise denoising process without adaptive early commitment. 
Fixed-threshold APD uses a single global confidence threshold for all tokens and commits positions whose confidence exceeds this threshold in parallel. 
If no position satisfies the threshold, it falls back to committing the highest-confidence token. 
TELL follows the same adaptive parallel decoding framework, but replaces the global threshold with token-specific calibrated thresholds. 
For a predicted token $\hat{v}_i$, TELL retrieves its calibrated threshold $\tau_{\hat{v}_i}$ from the threshold table. 
If the predicted token does not have a calibrated threshold, TELL falls back to the default threshold $\tau_{\mathrm{default}}$.

\subsection{Calibration Cost}
\label{sec:calibration_cost}

TELL introduces a one-time offline cost for collecting denoising trajectories and estimating token-specific thresholds. During calibration, we record the top-1 prediction, its confidence, and its agreement with the final Standard-decoding token at each intermediate denoising step. Once these trajectories are collected, constructing the token-threshold lookup table is lightweight and requires no additional GPU computation.

The calibration-size analysis in the main paper shows that TELL can already provide substantial decoding gains with a relatively small calibration set. For reference, collecting 100 complete calibration trajectories requires approximately 0.29 A100 GPU-hours, while the lookup-table construction itself takes approximately 124 CPU seconds. Using more calibration trajectories mainly improves token coverage and threshold estimation, rather than being necessary for the method to remain effective.

\subsection{Inference Algorithm}
\label{app:inference_algorithm}

In the main paper, we describe the inference procedure of TELL conceptually.
Here, we provide the detailed algorithm for calibrated confidence-aware
adaptive decoding within a single block.
Given a pre-computed token-level threshold table, TELL replaces the global
threshold used in conventional adaptive parallel decoding with token-specific
thresholds.
At each decoding step, the model predicts the top-1 token and its confidence
for every masked position.
The corresponding token-specific threshold is retrieved from the calibration
table if available; otherwise, the default threshold is used.
All positions whose confidence exceeds their thresholds are committed in
parallel.
If no position satisfies its threshold, TELL falls back to committing the
single highest-confidence position.

Algorithm~\ref{alg:tc_apd} summarizes the complete decoding procedure.

\begin{algorithm}[ht]
\caption{Calibrated Confidence-Aware Adaptive Decoding for a Single Block}
\label{alg:tc_apd}
\begin{algorithmic}[1]

\REQUIRE Prompt $\mathbf{x}$, block size $B$, threshold table
$\{\tau_v\}_{v\in\mathcal{V}}$, default threshold $\tau_{\mathrm{default}}$

\STATE Initialize $B$ masked positions

\WHILE{the current block is not fully decoded}

    \STATE Run the DLM to obtain top-1 predictions $\hat{v}_i$
    and confidences $c_i$ for all masked positions

    \FOR{each masked position $i$}
        \STATE Retrieve $\tau_i \leftarrow \tau_{\hat{v}_i}$ if available;
        otherwise $\tau_i \leftarrow \tau_{\mathrm{default}}$
    \ENDFOR

    \STATE $\mathcal{S} \leftarrow \{i : c_i \geq \tau_i\}$

    \IF{$\mathcal{S} \neq \emptyset$}
        \STATE Commit $\hat{v}_i$ for all $i \in \mathcal{S}$ in parallel
    \ELSE
        \STATE $i^\star \leftarrow \arg\max_i c_i$
        \STATE Commit $\hat{v}_{i^\star}$
    \ENDIF

\ENDWHILE

\RETURN Decoded block

\end{algorithmic}
\end{algorithm}

\section{TELL Decoding Behavior}
\label{appendix:additional_analysis}

\subsection{Vocabulary Wide Token-Conditioned Consistency}
\label{appendix:vocab_consistency}

In Section~\ref{sec:finding}, we show representative examples illustrating that
tokens can exhibit different final-consistency rates even at similar confidence
levels. We further examine whether this phenomenon holds broadly across the
vocabulary rather than only for selected tokens.

Using standard decoding traces on GSM8K, we group intermediate top-1
predictions into confidence bins of width 0.05. Within each bin, we compute
the final-consistency rate separately for each token. To avoid noisy estimates
in this analysis, we only include tokens with at least 20 observations in the
corresponding confidence bin. This support criterion is used only for this
diagnostic analysis and is independent of the calibration hyperparameters
$N_{\min}$ and $A_{\min}$.

Table~\ref{tab:vocab_consistency_dispersion} reports the distribution of
token-level final-consistency rates for several representative confidence
ranges. The results show substantial token-level variation even within narrow
confidence intervals. For example, for predictions with confidence in
$[0.70, 0.75)$, the overall final-consistency rate is 91.0\%, while the
10th and 90th percentiles across 548 sufficiently observed tokens are
81.5\% and 100.0\%, respectively. The variation is even larger at moderate
confidence levels: within $[0.50, 0.55)$, token-level final-consistency rates
range from 48.0\% at the 10th percentile to 83.3\% at the 90th percentile.

These results provide vocabulary-wide evidence that confidence alone does not
fully determine prediction stability. In particular, two predictions with
similar confidence can have substantially different empirical consistency
depending on the predicted token, motivating token-conditioned threshold
calibration.

\begin{table}[t]
\centering
\small
\caption{
Vocabulary-wide variation in token-level final consistency on GSM8K.
For each confidence bin, we report the overall consistency rate and the
distribution of token-specific consistency rates among tokens with at least
20 observations in that bin.
}
\label{tab:vocab_consistency_dispersion}
\begin{tabular}{lrrrrrr}
\toprule
Confidence & \# Tokens & Overall & P10 & Median & P90 & IQR \\
\midrule
$[0.50,0.55)$ & 645 & 70.3 & 48.0 & 68.5 & 83.3 & 16.4 \\
$[0.60,0.65)$ & 591 & 82.8 & 66.7 & 83.3 & 95.8 & 13.3 \\
$[0.70,0.75)$ & 548 & 91.0 & 81.5 & 91.9 & 100.0 & 8.9 \\
$[0.80,0.85)$ & 612 & 96.2 & 89.3 & 97.7 & 100.0 & 5.0 \\
$[0.90,0.95)$ & 913 & 99.1 & 98.2 & 100.0 & 100.0 & 0.0 \\
\bottomrule
\end{tabular}
\end{table}

\subsection{Decoding Trajectory and Final-Answer Analysis}
\label{appendix:trajectory_analysis}

We further analyze how adaptive parallel decoding changes the generation
trajectory relative to standard decoding. We emphasize that matching the
standard decoding trajectory is not an objective of TELL: the method uses
offline final consistency as a calibration signal for estimating token-specific
thresholds, while its final performance is evaluated by task accuracy and
decoding efficiency. We use standard decoding here only as a diagnostic
reference for understanding how different commitment policies affect generation.

\paragraph{Final-answer agreement.}
We first compare the final answers produced by accelerated decoding with those
from standard decoding on all 1,319 GSM8K test examples. We use the same
\texttt{lm-eval-harness} flexible answer extraction and normalization procedure
as in our main evaluation. As shown in
Table~\ref{tab:answer_transition}, fixed-threshold APD at 0.90 produces the
same final answer as standard decoding on 96.5\% of examples. TELL produces
the same final answer on 84.4\% and 85.7\% of examples at maximum thresholds
0.80 and 0.90, respectively.

Despite these differences in generated answers, task accuracy changes only
slightly. To better understand this behavior, we separate changes into
correct-to-incorrect (C$\rightarrow$I) and incorrect-to-correct
(I$\rightarrow$C) transitions relative to standard decoding. For TELL at
0.90, 69 standard-decoding-correct examples become incorrect, while 59
standard-decoding-incorrect examples become correct. The net difference is
therefore only 10 examples out of 1,319, corresponding to the small change
from 72.9\% to 72.1\% accuracy.

This analysis indicates that changes induced by earlier parallel commitment
are bidirectional rather than uniformly detrimental. TELL can follow
different generation trajectories and produce different answers on some
examples, while maintaining comparable aggregate task performance.

\begin{table}[th]
\centering
\small
\caption{
Final answer and correctness transition analysis on GSM8K.
Answer agreement is the fraction of examples whose extracted final answer
matches standard decoding. C$\rightarrow$I and I$\rightarrow$C indicate
correctness changes relative to standard decoding.
}
\label{tab:answer_transition}
\begin{tabular}{lrrrrr}
\toprule
Method & Acc. & NFE & Answer Agree. & C$\rightarrow$I & I$\rightarrow$C \\
\midrule
Fixed APD (0.80) & 73.0 & 60.6 & 89.5 & 44 & 46 \\
Fixed APD (0.90) & 72.9 & 77.5 & 96.5 & 17 & 17 \\
TELL (0.80)    & 72.3 & 53.8 & 84.4 & 74 & 66 \\
TELL (0.90)    & 72.1 & 56.4 & 85.7 & 69 & 59 \\
\bottomrule
\end{tabular}
\end{table}

\paragraph{Token-level trajectory agreement.}
We additionally compare the effective generated token sequences before the
terminal token. As shown in Table~\ref{tab:trajectory_agreement}, TELL has
substantially lower token-level agreement with standard decoding than
fixed-threshold APD. For example, at a maximum threshold of 0.90, TELL
achieves 60.1\% token-level agreement and 21.7\% exact-sequence agreement,
compared with 94.8\% and 80.1\% for fixed-threshold APD.

This result is consistent with the more aggressive commitment behavior enabled
by token-specific thresholds: committing tokens earlier can alter subsequent
denoising states and therefore lead to a different generation trajectory.
Importantly, trajectory agreement should not be interpreted as task accuracy
or as the calibration objective of TELL. As shown above, substantially
different token-level trajectories can still lead to the same final answer or
to a correct alternative answer. We therefore use this analysis only to
characterize the effect of token-level threshold calibration on the decoding
process.

\begin{table}[th]
\centering
\small
\caption{
Agreement with standard decoding on GSM8K after truncating each generation
at its terminal token. Token agreement measures position-wise token identity,
while exact agreement requires the entire effective generated sequence to
match. These metrics are diagnostic and are not optimization objectives of
TELL.
}
\label{tab:trajectory_agreement}
\begin{tabular}{lrr}
\toprule
Method & Token Agree. & Exact Seq. Agree. \\
\midrule
Fixed APD (0.80) & 79.3 & 45.8 \\
Fixed APD (0.90) & 94.8 & 80.1 \\
TELL (0.80)    & 59.5 & 20.7 \\
TELL (0.90)    & 60.1 & 21.7 \\
\bottomrule
\end{tabular}
\end{table}

\paragraph{\rebuttaltext{Per-iteration trajectory shift.}}
\rebuttaltext{
The sequence-level analysis above shows that TELL can follow substantially different decoding paths from Standard decoding. To examine how this divergence develops during accelerated decoding, we further run 500 paired GSM8K examples with per-iteration logging. We use the final tokens produced by Standard decoding at each position as a common diagnostic reference and apply the same TELL threshold criteria to intermediate predictions from both Standard and TELL trajectories.
}

\rebuttaltext{
Among intermediate predictions that satisfy the TELL threshold criterion, 99.06\% of those observed along Standard-decoding trajectories agree with the corresponding Standard final token. In contrast, the agreement is 62.42\% along TELL trajectories. The agreement further decreases from 94.0\% in the first decoding block to 48.6\% in the seventh block, indicating that early commitment progressively changes subsequent denoising states. We emphasize that the 62.42\% value measures agreement with Standard final tokens rather than token correctness. Standard decoding is used only as a common reference; comparing committed tokens with TELL's own final output would not provide a meaningful measure of trajectory divergence.
}

\begin{table}[th]
\caption{\rebuttaltext{Per-iteration trajectory agreement on 500 paired GSM8K examples. We apply the same TELL acceptance criterion to predictions from both decoding trajectories and measure agreement with the corresponding Standard-decoding final token.}}
\label{tab:trajectory_shift}

\begin{center}
\resizebox{0.72\textwidth}{!}{%
\begin{tabular}{l|c}
\toprule
\textbf{Trajectory Source}
& \textbf{Agreement with Standard Final Token (\%)} \\
\midrule

Standard decoding trajectory
& 99.06 \\

TELL trajectory
& 62.42 \\

\bottomrule
\end{tabular}%
}
\end{center}
\end{table}

\subsection{Threshold Coverage and Capping Diagnostics}
\label{appendix:threshold_diagnostics}

We next examine how frequently the calibrated threshold table is used during
actual TELL decoding and how often token-specific thresholds are affected by
the maximum-threshold cap. This analysis is performed on GSM8K using the same
Minerva-Math calibrated threshold table as in the main experiments.

Table~\ref{tab:threshold_diagnostics} reports candidate-level threshold
coverage and capping statistics. Approximately 86\% of candidate predictions
correspond to tokens with a calibrated token-specific threshold, while the
remaining 14\% use the default threshold because the predicted token does not
satisfy the calibration support constraints. This shows that the calibrated
table covers the large majority of token predictions encountered during
inference.

The effect of threshold capping depends strongly on the selected operating
point. With a maximum threshold of 0.90, only 0.25\% of candidate predictions
and 0.26\% of committed tokens use a threshold that has been clipped by the
maximum threshold. Thus, capping has negligible effect at our default 0.90
operating point. In contrast, when the maximum threshold is reduced to 0.80,
33.9\% of candidate predictions and 29.8\% of committed tokens are affected
by the cap, reflecting the more aggressive decoding regime induced by the
lower maximum threshold.

\begin{table}[ht]
\centering
\small
\caption{
Threshold-table coverage and capping statistics on GSM8K.
Token-specific coverage denotes the fraction of candidate predictions whose
predicted token has a calibrated threshold; the remaining predictions use the
default threshold. ``Capped candidates'' and ``capped commits'' denote the
fractions for which the calibrated threshold exceeds the selected maximum
threshold before clipping.
}
\label{tab:threshold_diagnostics}
\begin{tabular}{lrrrr}
\toprule
$\tau_{\max}$ &
Token-specific &
Default &
Capped candidates &
Capped commits \\
\midrule
0.80 & 86.7 & 13.3 & 33.9 & 29.8 \\
0.90 & 86.0 & 14.0 & 0.25 & 0.26 \\
\bottomrule
\end{tabular}
\end{table}

\paragraph{Paired uncertainty analysis.}
Because decoding is deterministic under our evaluation setting, we do not
repeat inference with different random seeds. Instead, we quantify
example-level uncertainty using paired bootstrap resampling over the 1,319
GSM8K test examples. Relative to fixed-threshold APD, TELL reduces NFE by
6.86 at the 0.80 operating point (95\% CI: $[-7.22,-6.50]$) and by 21.11
at the 0.90 operating point (95\% CI: $[-21.62,-20.61]$). This confirms
that the observed efficiency improvements are consistent across evaluation
examples rather than being driven by a small subset of inputs.

\subsection{\rebuttaltext{Statistical Reliability of Threshold Estimation}}
\label{sec:statistical_reliability}

\rebuttaltext{
The empirical consistency target $\rho$ is used as an offline calibration criterion rather than a formal guarantee on unseen or accelerated decoding trajectories. We therefore conduct additional analyses to evaluate the statistical reliability of the estimated token-specific thresholds, including held-out validation, confidence-bound-based threshold selection, and sensitivity to calibration sampling.
}

\paragraph{\rebuttaltext{Held-out validation.}}
\rebuttaltext{
We first evaluate whether the calibrated thresholds generalize to unseen standard-decoding trajectories. We estimate token-specific thresholds using 4,000 calibration trajectories and evaluate them on a disjoint set of 1,000 trajectories. Among threshold-accepted intermediate predictions, the aggregate observed agreement with the corresponding final token is 99.443\%, with a 95\% Wilson confidence interval of [99.431\%, 99.454\%]. This is close to the calibration target $\rho=0.995$, indicating that the estimated thresholds generalize well in aggregate to unseen standard-decoding traces.
}

\rebuttaltext{
We further stratify tokens by the number of accepted observations available in the held-out validation set. As shown in Table~\ref{tab:heldout_consistency}, agreement improves substantially with token support. Rarely observed tokens exhibit lower agreement, whereas tokens with at least 100 accepted observations achieve 99.47\% agreement. This motivates the use of minimum-support constraints and conservative fallback thresholds for poorly supported tokens.
}

\begin{table}[t]
\caption{\rebuttaltext{Held-out final-token agreement on 1,000 independent standard-decoding trajectories, stratified by the number of threshold-accepted observations per token.}}
\label{tab:heldout_consistency}

\begin{center}
\resizebox{0.75\textwidth}{!}{%
\begin{tabular}{c|cc}
\toprule
\textbf{Accepted Occurrences per Token}
& \textbf{\# Token Types}
& \textbf{Final-Token Agreement (\%)} \\
\midrule
1--9     & 47  & 94.09 \\
10--24   & 125 & 95.14 \\
25--49   & 190 & 97.04 \\
50--99   & 272 & 98.45 \\
$\geq$100 & 599 & 99.47 \\
\bottomrule
\end{tabular}%
}
\end{center}
\end{table}

\paragraph{\rebuttaltext{Confidence-bound-based threshold selection.}}
\rebuttaltext{
The minimum-support constraint $A_{\min}=100$ is designed to reduce noisy estimates, but it does not itself provide a statistical guarantee that the underlying consistency probability exceeds $\rho$. We therefore consider a more conservative threshold-selection rule based on the one-sided 95\% Wilson lower confidence bound. Specifically, a candidate threshold is accepted only when the lower confidence bound of its empirical final-consistency rate is at least $\rho=0.995$. Unlike the empirical rule, this variant does not apply the maximum-threshold cap: a valid Wilson-selected threshold is used as is and may exceed $\tau_{\max}=0.90$ (up to $1.00$), which is the case for 42 of the resulting 491 valid thresholds. Tokens without a valid Wilson-based threshold still fall back to $\tau_{\text{default}}=0.90$. Consequently, the downstream difference between the two rules reflects both the stricter acceptance criterion and the absence of the maximum-threshold cap.}

\rebuttaltext{
As shown in Table~\ref{tab:wilson_threshold_stats}, this criterion reduces the number of valid token-specific thresholds from 1,453 to 491. Nevertheless, these thresholds retain 7.36M of the 7.78M accepted calibration records (94.69\%), indicating that the confidence-bound criterion primarily removes weakly supported token types while preserving most high-frequency calibration coverage.
}

\begin{table}[ht]
\caption{\rebuttaltext{Comparison between the empirical threshold-selection rule and the more conservative one-sided 95\% Wilson lower-bound rule.}}
\label{tab:wilson_threshold_stats}

\begin{center}
\resizebox{0.72\textwidth}{!}{%
\begin{tabular}{l|cc}
\toprule
\textbf{Statistic}
& \textbf{Empirical Rule}
& \textbf{Wilson Lower-Bound Rule} \\
\midrule
Eligible token types
& 1,898 & 1,898 \\

Valid token thresholds
& 1,453 & 491 \\

Accepted calibration records
& 7,777,598 & 7,364,280 \\
\bottomrule
\end{tabular}%
}
\end{center}
\end{table}

\rebuttaltext{
We further evaluate both threshold-selection rules on downstream tasks. Table~\ref{tab:wilson_downstream} shows that the more conservative Wilson rule slightly increases NFE while preserving comparable task performance. Thus, stronger statistical filtering can substantially reduce the number of token-specific thresholds while retaining a competitive speed--quality trade-off.
}

\begin{table}[ht]
\caption{\rebuttaltext{Downstream comparison of empirical and Wilson lower-bound threshold selection on LLaDA-8B-Instruct.}}
\label{tab:wilson_downstream}

\begin{center}
\resizebox{0.95\textwidth}{!}{%
\begin{tabular}{l|cc|cc|cc|ccc}
\toprule
\textbf{Method}
& \multicolumn{2}{c|}{\textbf{GSM8K}}
& \multicolumn{2}{c|}{\textbf{MATH500}}
& \multicolumn{2}{c|}{\textbf{HumanEval}}
& \multicolumn{3}{c}{\textbf{Average}} \\

& \textbf{Acc.} & \textbf{NFE}
& \textbf{Acc.} & \textbf{NFE}
& \textbf{Acc.} & \textbf{NFE}
& \textbf{Acc.} & \textbf{NFE} & \textbf{SpeedUp} \\
\midrule

Standard decoding
& 73.16 & 256.00
& 31.40 & 256.00
& 37.20 & 256.00
& 47.25 & 256.00 & x1.00 \\

TELL (Wilson)
& 72.86 & 63.37
& 31.80 & 87.65
& 37.80 & 72.91
& 47.49 & 74.64 & x3.43 \\

TELL (Empirical)
& 73.24 & 57.17
& 32.20 & 83.10
& 37.80 & 67.13
& 47.75 & 69.13 & x3.70 \\

\bottomrule
\end{tabular}%
}
\end{center}

\end{table}

\section{\rebuttaltext{Additional Robustness Analysis}}
\label{sec:additional_robustness}

\subsection{\rebuttaltext{Matched-NFE Comparison with Paired Uncertainty}}
\label{sec:matched_nfe}

\rebuttaltext{
The main experiments compare TELL and fixed-threshold APD across multiple operating points. To further control for differences in computational budget, we tune the fixed threshold to closely match the average NFE of TELL and evaluate both methods on the same examples. We additionally use paired bootstrap resampling to quantify example-level uncertainty in both accuracy and NFE differences.
}

\begin{table}[ht]
\caption{\rebuttaltext{Matched-compute comparison between fixed-threshold APD and TELL. The fixed threshold is set to 0.77 to closely match the NFE of TELL. Confidence intervals are obtained using 20,000 paired bootstrap samples.}}
\label{tab:matched_nfe}

\begin{center}
\resizebox{0.99\textwidth}{!}{%
\begin{tabular}{l|ccc|ccc}
\toprule
\textbf{Benchmark}
& \textbf{Fixed Acc.}
& \textbf{TELL Acc.}
& \textbf{$\Delta$Acc. (95\% CI)}
& \textbf{Fixed NFE}
& \textbf{TELL NFE}
& \textbf{$\Delta$NFE (95\% CI)} \\
\midrule

GSM8K
& 72.33
& 73.24
& $+0.91~[-0.68,\,+2.50]$
& 56.54
& 57.17
& $+0.63~[+0.24,\,+1.03]$ \\

MATH500
& 30.80
& 32.20
& $+1.40~[-0.60,\,+3.60]$
& 82.27
& 83.10
& $+0.83~[+0.19,\,+1.52]$ \\

HumanEval
& 37.20
& 37.80
& $+0.61~[-1.83,\,+3.05]$
& 69.38
& 67.13
& $-2.24~[-5.54,\,+0.85]$ \\

\bottomrule
\end{tabular}%
}
\end{center}
\end{table}

\rebuttaltext{
As shown in Table~\ref{tab:matched_nfe}, TELL achieves higher accuracy point estimates across all three benchmarks under closely matched computational budgets. This supports our motivation that a single global threshold cannot account for token-dependent confidence--consistency characteristics, whereas token-level calibration enables more flexible commitment decisions. The paired confidence intervals for accuracy include zero, so we do not claim statistical significance; nevertheless, the consistent direction of the point estimates suggests a favorable accuracy--efficiency trade-off for TELL at comparable inference cost.
}

\begin{table*}[th]
\caption{\rebuttaltext{Transferability of the same Minerva-Math calibration table across inference configurations and model variants without recalibration. Average speedup is measured relative to Standard decoding under the corresponding configuration.}}
\label{tab:configuration_transfer}

\begin{center}
\resizebox{0.96\textwidth}{!}{%
\begin{tabular}{ll|ccc|ccc}
\toprule
\textbf{Setting}
& \textbf{Method}
& \multicolumn{3}{c|}{\textbf{Accuracy}}
& \multicolumn{3}{c}{\textbf{Average}} \\

&
& \textbf{GSM8K}
& \textbf{MATH500}
& \textbf{HumanEval}
& \textbf{Acc.}
& \textbf{NFE}
& \textbf{SpeedUp} \\
\midrule

Block size = 8
& Standard decoding
& 72.33 & 30.80 & 37.80
& 46.98 & 256.00 & x1.00 \\

& Fixed APD (0.90)
& 72.78 & 31.00 & 39.02
& 47.60 & 113.72 & x2.25 \\

& TELL (0.90)
& 73.46 & 30.60 & 38.41
& 47.49 & 92.81 & x2.76 \\

\midrule

Max length = 512
& Standard decoding
& 75.70 & 36.20 & 34.15
& 48.68 & 512.00 & x1.00 \\

& Fixed APD (0.90)
& 75.21 & 36.60 & 34.15
& 48.65 & 137.79 & x3.72 \\

& TELL (0.90)
& 75.89 & 37.40 & 34.15
& 49.15 & 100.19 & x5.11 \\

\midrule

Chat template
& Standard decoding
& 70.05 & 33.20 & 8.54
& 37.26 & 256.00 & x1.00 \\

& Fixed APD (0.90)
& 69.90 & 33.40 & 8.54
& 37.28 & 86.26 & x2.97 \\

& TELL (0.90)
& 70.20 & 35.80 & 7.92
& 37.97 & 66.15 & x3.87 \\

\midrule

INT8 GPTQ
& Standard decoding
& 73.67 & 33.33 & 42.07
& 49.69 & 256.00 & x1.00 \\

& Fixed APD (0.90)
& 75.67 & 33.67 & 42.68
& 50.67 & 90.76 & x2.82 \\

& TELL (0.90)
& 76.33 & 36.00 & 38.41
& 50.25 & 65.17 & x3.93 \\

\midrule

GRPO checkpoint
& Standard decoding
& 87.41 & 37.40 & 42.68
& 55.83 & 256.00 & x1.00 \\

& Fixed APD (0.90)
& 84.76 & 32.20 & 41.46
& 52.81 & 61.81 & x4.14 \\

& TELL (0.90)
& 83.17 & 31.00 & 40.24
& 51.47 & 45.95 & x5.57 \\

\bottomrule
\end{tabular}%
}
\end{center}
\end{table*}

\subsection{\rebuttaltext{Transfer across Inference Configurations and Model Variants}}
\label{sec:configuration_transfer}

\rebuttaltext{
We further examine whether a calibration table can be reused when inference configurations or model variants change. We directly reuse the same threshold table calibrated from 5,000 Minerva-Math trajectories on LLaDA-8B-Instruct, without recalibration, and evaluate transfer across different block sizes, generation lengths, prompting formats, INT8 quantization, and a GRPO-fine-tuned checkpoint. For each setting, we compare TELL with Standard decoding and fixed-threshold APD under the same configuration.
}

\rebuttaltext{
As shown in Table~\ref{tab:configuration_transfer}, the calibration table transfers well across changes in block size, generation length, and prompting format, where TELL preserves comparable task performance while providing stronger decoding efficiency than fixed-threshold APD. The chat-template setting substantially changes HumanEval performance for all decoding methods, suggesting that this result is primarily driven by the prompting format rather than the threshold-transfer mechanism.
}

\rebuttaltext{
Transfer across model variants is less uniform. After INT8 quantization, TELL retains a clear efficiency benefit, although the accuracy effect varies across benchmarks. In contrast, directly applying the original calibration table to the GRPO-fine-tuned checkpoint leads to a larger quality degradation. These results suggest that token-specific thresholds are relatively robust to inference-time configuration changes, while substantial changes to the model parameters may alter token-level confidence--consistency relationships and therefore require recalibration.
}

\rebuttaltext{
For the INT8 GPTQ setting, we evaluate subsets of GSM8K and MATH500 together with the full HumanEval benchmark due to the substantially higher runtime of quantized decoding in our implementation.
}

\end{document}